\documentclass[10pt,twocolumn,letterpaper]{article}

\usepackage[pagenumbers]{cvpr}

\renewcommand{\paragraph}[1]{\vspace{.5em}\noindent\textbf{#1}}

\newcommand{\lang}{GeoFunc}
\newcommand{\model}{\mbox{Code-Any-Shape}}
\newcommand{\dataset}{\mbox{CAS-600K}}
\newcommand{\bench}{\mbox{CAS-Bench}}

\usepackage{tabularx}
\usepackage{colortbl}
\newcolumntype{L}{>{\raggedright\arraybackslash}X}
\newcommand{\yes}{$\checkmark$}

\usepackage{pifont}
\usepackage[nointegrals]{wasysym}

\AtEndPreamble{%
  \crefname{figure}{Fig.}{Figs.}\Crefname{figure}{Figure}{Figures}%
  \crefname{equation}{Eq.}{Eqs.}\Crefname{equation}{Equation}{Equations}}

\definecolor{cvprblue}{rgb}{0.21,0.49,0.74}
\usepackage[pagebackref,breaklinks,colorlinks,allcolors=cvprblue]{hyperref}
\hypersetup{pdftitle={Code Any Shape: Feedforward 3D Program Generation from a Single Image},
  pdfauthor={Zehan Zheng, Wei Cao, Chenlong Wang, Xingrui Wang, Esther Xu Fei, Jianwen Xie, Yaoyao Liu, Jieneng Chen, Alan Yuille}}

\makeatletter
\renewcommand*\l@section{\@dottedtocline{1}{0em}{2em}}
\renewcommand*\numberline[1]{\hb@xt@\@tempdima{\hfil#1\hskip 1em}}
\makeatother

\title{Code Any Shape: Feedforward 3D Program Generation from a Single Image}

\author{
Zehan Zheng\textsuperscript{1*} \quad
Wei Cao\textsuperscript{2*} \quad
Chenlong Wang\textsuperscript{1*} \quad
Xingrui Wang\textsuperscript{1} \quad
Esther Xu Fei\textsuperscript{1}\\
Jianwen Xie\textsuperscript{3} \quad
Yaoyao Liu\textsuperscript{2\textdagger} \quad
Jieneng Chen\textsuperscript{4\textdagger} \quad
Alan Yuille\textsuperscript{1\textdagger}\\[0.5em]
{\normalsize
\textsuperscript{1}Johns Hopkins University \quad
\textsuperscript{2}University of Illinois Urbana-Champaign \quad
\textsuperscript{3}Lambda \quad
\textsuperscript{4}Stanford University}\\[0.3em]
{\small\textsuperscript{*}Equal contribution \quad \textsuperscript{\textdagger}Equal advising}\\[0.4em]
{\normalsize\href{https://dyfcalid.github.io/code-any-shape/}{https://dyfcalid.github.io/code-any-shape/}}
}

\begin{document}
\twocolumn[{%
  \renewcommand\twocolumn[1][]{#1}%
  \maketitle
  \begin{center}
  \includegraphics[width=\linewidth]{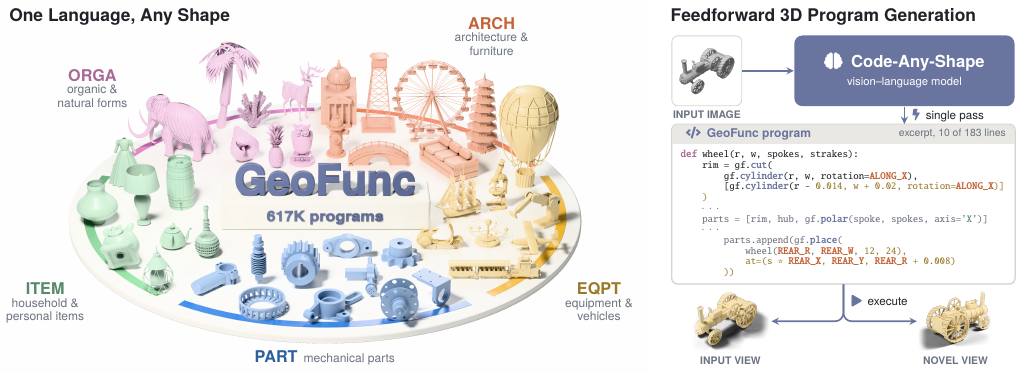}
  \captionof{figure}{\textbf{One language, any shape.} \emph{Left:} shapes from \dataset{} across five domains (mechanical parts, architecture \& furniture, household \& personal items, equipment \& vehicles, and organic \& natural forms), all written in one unified general-purpose geometry language, \lang{}. \emph{Right:} from a single image, \model{} writes a \lang{} program in one pass. Executing the program builds the 3D shape, shown from the input view and a novel view.
  }
  \label{fig:teaser}
\end{center}

}]
\addtocontents{toc}{\protect\setcounter{tocdepth}{-1}}
\begin{abstract}
Most 3D shapes are represented as meshes or other dense formats, which are unstructured and difficult to edit.
Code offers a compelling alternative: programs express shapes as structured, editable compositions of parametric operations and can be generated autoregressively by leveraging the priors of large language models.
However, existing image-to-program methods are either restricted to mechanical CAD models or rely on iterative render-and-compare agents that incur high inference costs.
To bridge this gap, we present \textbf{\model{}}, a vision-language model that generates image-aligned 3D programs in a single forward pass.
Specifically, we introduce \lang{}, a unified general-purpose geometry language, and construct \dataset{}, a large-scale corpus of 617K image-3D-code triplets spanning 19.8K categories across five domains, alongside the \bench{} evaluation benchmark.
Trained on this data via supervised fine-tuning and reinforcement learning with hierarchical execution-grounded rewards, \model{} demonstrates strong visual-geometric alignment.
Extensive experiments show that it surpasses frontier proprietary models in geometric accuracy, matches agent-based methods at roughly 200$\times$ lower cost, and achieves state-of-the-art performance on \bench{} and three external benchmarks.
\end{abstract}

\section{Introduction}
\label{sec:intro}

3D content creation has made remarkable strides in recent years. From Large Reconstruction Models (LRMs)~\cite{hong2024lrm} to generative frameworks like TRELLIS~\cite{xiang2025trellis,chen2026sam3d}, it is now possible to synthesize detailed 3D assets from a single image. However, these methods typically output meshes or other dense formats that lack explicit structural hierarchy, making the resulting geometry difficult to edit or reuse.

Meanwhile, code representations have gained growing traction, as much 3D content is authored as programmatic assets, such as CAD programs~\cite{wu2021deepcad}, Blender scripts~\cite{blender}, or procedural generators~\cite{raistrick2023infinigen}. These 3D programs express shapes as structured compositions of parametric operations, which are compact and interpretable, enabling intuitive editing via named parameters. Moreover, because programs are inherently text-based, they can be generated autoregressively by leveraging the priors of large language models (LLMs) pretrained on massive code corpora.

However, generating such programs directly from images remains challenging. Prior models are confined to narrow domains such as CAD~\cite{doris2026cadcoder,kolodiazhnyi2025cadrille} or specific procedural object classes~\cite{zhang2025procgen3d} and materials~\cite{li2025vlmaterial}. For general-purpose geometry, existing methods rely on vision-language model (VLM) agents to iteratively render candidate programs, compare them with the target image, and revise the code across multiple rounds~\cite{he2026thinkinginblender,yin2026viga,noor2026nova3d}. Because underlying VLMs lack inherent visual-geometric alignment: a mapping between image depictions, program parameters and operations, and the 3D shape they construct. The agent must re-establish this correspondence from scratch for every object, incurring substantial latency and inference cost~\cite{liu20263dharnessbench,gao20263dcodeverse}.

Our core insight is to learn this alignment rather than test-time search, shifting the render-and-compare loop from inference into training. Realizing this paradigm requires three key ingredients. First, a unified language: existing geometry code is fragmented across disparate dialects~\cite{cadquery,openscad,featurescript}
while raw Blender scripts are verbose and heavily stateful. Second, diverse program data: current datasets are either restricted to CAD parts~\cite{wu2021deepcad,pyatov2026cadfs,elistratov2026cadevolve,ataei2026zerotocad}, or rely on limited procedural skeletons and generators~\cite{dai2026meshcoder,gao20263dcodebench,lyu2026rfwa}. Third, verifiable training signals: a deterministic execution environment with geometric feedback for scalable alignment.

To address these challenges, we introduce \lang{}, a lightweight functional geometry language built on Blender, featuring a compact vocabulary and deterministic execution
for cross-source standardization.
Leveraging this unified representation, we construct \dataset{} and the accompanying evaluation set \bench{} by translating public datasets from more than twenty sources and synthesizing data using agents through three different routes.
Trained on these large-scale image-3D-code triplets via supervised fine-tuning followed by reinforcement learning with hierarchical execution-grounded rewards, Code-Any-Shape generates aligned programs in a single forward pass.

Under single-pass inference, \model{} accurately recovers 80.7\% shapes within a Chamfer Distance of 0.02, far surpassing the best proprietary model (47.5\%) and even outperforming multi-view CAD-specific baselines~\cite{kolodiazhnyi2025cadrille,elistratov2026cadevolve}. It matches iterative render-and-compare agents at less than 1/200th of the cost and achieves state-of-the-art geometric accuracy on CAS-Bench and three external benchmarks~\cite{gao20263dcodebench,doris2026cadbench,zhang2026benchcad}.

In summary, our contributions are:
\begin{itemize}
\item \textbf{\lang{}}. A unified functional geometry language with one vocabulary of 86 words in 11 families spans CAD, mesh and procedural modeling. Functionality, determinism, and canonicalization lead to more consistent training objectives with token efficiency.

\item \textbf{\dataset{} and \bench{}.} 617K image-3D-code triplets verified by execution, translated from 24 public datasets or written by agents.
\dataset{} has 386K distinct program skeletons over 19.8K categories in five domains, while \bench{} offers a more comprehensive evaluation of diverse 3D program generation.

\item \textbf{\model{}.} A vision-language model maps an image to a \lang{} program in a single pass. It learns the alignment from paired data and hierarchical rewards, achieving higher geometric accuracy at a lower cost.
\end{itemize}

\section{Related Work}
\label{sec:related}

\paragraph{Image-to-3D and Inverse Graphics.}
Modern feedforward reconstruction and generative models~\cite{hong2024lrm,xiang2025trellis,xiang2026trellis2,chen2026sam3d} achieve high geometric fidelity across diverse objects—recovering dense meshes, 3D Gaussians, or neural fields.
Yet, these outputs remain static and non-parametric, hiding the underlying modeling operations required for editing.
Inverse graphics addresses this limitation by inferring explicit structures and parameters via analysis-by-synthesis. But they struggle to scale: optimization-based methods incur heavy per-image computation~\cite{picture}, while amortized predictors remain confined to narrow domain-specific languages (DSLs)~\cite{ritchie2016nguided,sharma2018csgnet,tian2019shape2prog,jones2020shapeassembly}, fixed procedural node graphs~\cite{pearl2025geocode,zhao2025dipcg,jones2023shapecoder}, or a few object categories~\cite{zhang2025procgen3d}.
Our approach bridges both lines of work, combining the geometric fidelity of modern 3D generators with the editability and interpretability of programmatic representations.

\paragraph{Learned 3D Code Generation.}
Representing geometry as executable code has gained significant traction in CAD, where recent models synthesize command sequences or scripts from text~\cite{khan2024text2cad}, images~\cite{doris2026cadcoder,wang2025gacocad,kolodiazhnyi2025cadrille,elistratov2026cadevolve}, point clouds~\cite{rukhovich2025cadrecode}, or meshes~\cite{nehme2026cadfit}. However, these approaches remain tightly coupled to parametric CAD kernels, limiting their generalization to broader 3D assets.
Beyond CAD, research explores procedural representations, such as material graphs from images~\cite{li2025vlmaterial} and Blender code for shapes from text~\cite{du2024blenderllm,luu2026bioinspired123d} or point clouds~\cite{dai2026meshcoder}. Our method further overcomes domain and modality bottlenecks, directly synthesizing open-domain 3D programs from a single image.

\paragraph{Geometry Languages and Program Corpora.}
Programmatic 3D representations remain fragmented across CAD dialects~\cite{cadquery,openscad,featurescript}, Blender Python~\cite{blender}, and procedural generators such as Infinigen~\cite{raistrick2023infinigen}.
While recent efforts introduce LLM-friendly abstractions — such as ProcFunc~\cite{raistrick2026procfunc}, Scene Language~\cite{zhang2025scenelanguage}, Proc3D~\cite{raji2026proc3d}, aDSL~\cite{wang2026adsl}, and Sand3D~\cite{sand3d2026} — these designs still target specific task paradigms or cover a limited range of general geometric modeling.
Concurrently, emerging program corpora~\cite{zhou2026articraft,lyu2026rfwa,gao20263dcodeverse} are scattered across heterogeneous formats, lacking the canonical representation for scalable visual-geometric alignment.
The unified \lang{} and \dataset{} that we propose are designed precisely to bridge this gap.

\paragraph{Agent and Execution Feedback.}
Program execution naturally provides verifiable feedback on syntactic validity and rendered geometry. Recent LLM and VLM agents exploit this signal via inference-time render-and-compare loops for object~\cite{he2026thinkinginblender,yin2026viga,noor2026nova3d,wang2026adsl} and scene synthesis~\cite{hu2024scenecraft,li2026legoanything,huang2024blenderalchemy}. However, iterative visual refinement incurs substantial latency and API costs, often requiring minutes and dollars per asset~\cite{liu20263dharnessbench,gao20263dcodeverse}.
Alternatively, execution feedback can serve as verifiable rewards for reinforcement learning~\cite{le2022coderl,yu2026dapo,zheng2025gspo,shao2024deepseekmath}, as explored in 2D vector graphics~\cite{rodriguez2026rlrf}, CAD domains~\cite{kolodiazhnyi2025cadrille}, and non-programmatic 3D generation~\cite{tang2026ar3dr1}.
Building on this paradigm, we design a hierarchical execution-grounded reward mechanism for open-domain 3D programs, effectively shifting the render-and-compare loop from expensive test-time search into training to enable single-pass generation.

\section{\lang{}: A Unified Geometry Language}
\label{sec:geofunc}

\begin{figure}[t]
  \centering
  \includegraphics[width=\linewidth]{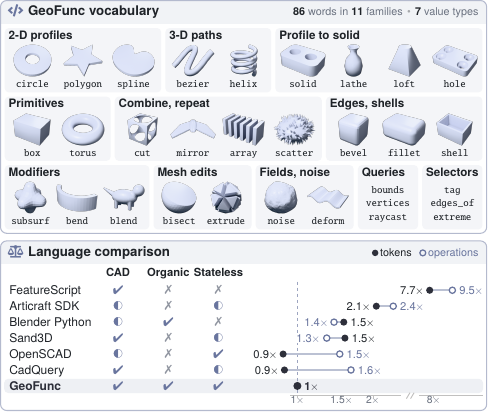}
  \caption{
  \textbf{\lang{} at a glance.}
  \textit{Top}: the vocabulary of 86 words in 11 families, with frequent words over shapes they build.
  \textit{Bottom}: The same objects written in other languages, relative to \lang{}: tokens (dot) and operations (ring), as medians over up to 2,000 objects per source dataset.
  Marks: native CAD features, organic modeling and stateless operations; \ding{52}~yes, \LEFTcircle~partly, \ding{55}~no.
  }
  \label{fig:geofunc}
  \vspace{-1em}
\end{figure}

\begin{figure*}[t]
  \centering
  \includegraphics[width=\linewidth]{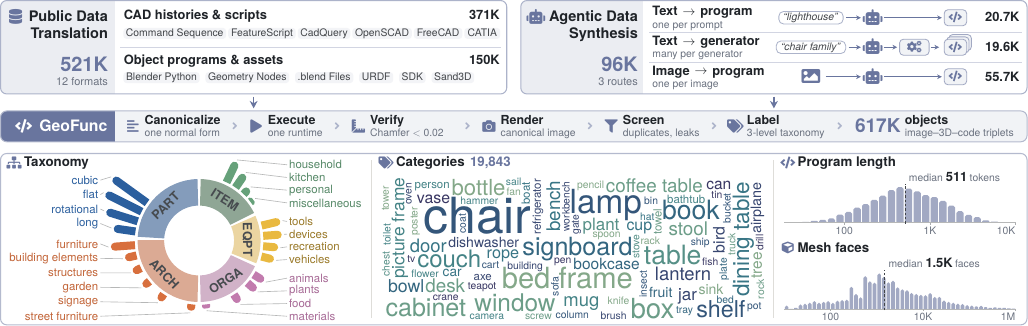}
  \caption{\textbf{\dataset{}: construction and composition.} \emph{Top:} public programs in 12 source formats are translated into \lang{}, and agents synthesize new ones along three routes: one program per text prompt, a generator per object family that is then sampled, or one program per image. \emph{Middle:} every program is canonicalized, executed, verified against its source geometry, rendered, screened for duplicates and test-set leakage, and labeled. \emph{Bottom:} the taxonomy (one bar per subdomain, its length growing with the square root of the subdomain's objects, on a ring of the five domains), the categories of ARCH, ITEM, EQPT and ORGA, each sized by its number of objects, and the distributions of program length and of mesh faces (a 1-in-40 sample).}
  \label{fig:data}
\end{figure*}

\begin{table*}[t]
  \centering
  \footnotesize
  \setlength{\tabcolsep}{4.5pt}
  \definecolor{tabpart}{HTML}{2B5F9E}
  \definecolor{tabarch}{HTML}{C26437}
  \definecolor{tabitem}{HTML}{578968}
  \definecolor{tabeqpt}{HTML}{9A7A2A}
  \definecolor{taborga}{HTML}{A76A96}
  \begin{tabular}{@{}l l l@{\hspace{4pt}}r r rrrr@{\hspace{12pt}}l@{\hspace{-11pt}}c@{}}
  \toprule
   & & & & \multicolumn{6}{c}{Skeletons / Generators} & \\
  \cmidrule(lr){5-10}
  Dataset & Language & Source & Programs & \textcolor{tabpart}{PART} & \textcolor{tabarch}{ARCH} & \textcolor{tabitem}{ITEM} & \textcolor{tabeqpt}{EQPT} & \textcolor{taborga}{ORGA} & All & Categories \\
  \midrule
  DeepCAD~\cite{wu2021deepcad} & JSON sequence & Human & 178K & 35.9K & \hphantom{00.}\makebox[0pt][c]{/}\hphantom{0K} & \hphantom{00.}\makebox[0pt][c]{/}\hphantom{0K} & \hphantom{00.}\makebox[0pt][c]{/}\hphantom{0K} & \hphantom{00.}\makebox[0pt][c]{/}\hphantom{0K} & 35.9K & \multicolumn{1}{c}{/} \\
  Fusion 360 Gallery~\cite{willis2021fusion360} & JSON sequence & Human & 8.6K & 6.2K & \hphantom{00.}\makebox[0pt][c]{/}\hphantom{0K} & \hphantom{00.}\makebox[0pt][c]{/}\hphantom{0K} & \hphantom{00.}\makebox[0pt][c]{/}\hphantom{0K} & \hphantom{00.}\makebox[0pt][c]{/}\hphantom{0K} & 6.2K & \multicolumn{1}{c}{/} \\
  CADFS~\cite{pyatov2026cadfs} & FeatureScript & Human & 450K & \underline{279K} & \hphantom{00.}\makebox[0pt][c]{/}\hphantom{0K} & \hphantom{00.}\makebox[0pt][c]{/}\hphantom{0K} & \hphantom{00.}\makebox[0pt][c]{/}\hphantom{0K} & \hphantom{00.}\makebox[0pt][c]{/}\hphantom{0K} & 279K & \multicolumn{1}{c}{/} \\
  CADEvolve-core~\cite{elistratov2026cadevolve} & CadQuery & Generator & 74.6K & 7.9K & \hphantom{00.}\makebox[0pt][c]{/}\hphantom{0K} & \hphantom{00.}\makebox[0pt][c]{/}\hphantom{0K} & \hphantom{00.}\makebox[0pt][c]{/}\hphantom{0K} & \hphantom{00.}\makebox[0pt][c]{/}\hphantom{0K} & 7.9K$^{\dagger}$ & \multicolumn{1}{c}{/} \\
  Zero-to-CAD~\cite{ataei2026zerotocad} & CadQuery & Agent & \llap{\textbf{1.0M}\ }{\fontsize{6}{7}\selectfont(100K)}$^{\ddagger}$ & \textbf{989K} {\fontsize{6}{7}\selectfont(98.9K)} & \hphantom{00.}\makebox[0pt][c]{/}\hphantom{0K} & \hphantom{00.}\makebox[0pt][c]{/}\hphantom{0K} & \hphantom{00.}\makebox[0pt][c]{/}\hphantom{0K} & \hphantom{00.}\makebox[0pt][c]{/}\hphantom{0K} & \textbf{989K} {\fontsize{6}{7}\selectfont(98.9K)} & \multicolumn{1}{c}{/} \\
  \midrule
  BlendNet~\cite{du2024blenderllm} & Blender Python & Agent, Human & 12.1K & \hphantom{00.}\makebox[0pt][c]{/}\hphantom{0K} & 933 & 2.5K & 3.8K & 786 & 8.1K & 1.4K \\
  MeshCoder~\cite{dai2026meshcoder} & Blender Python & Generator & 110K & \hphantom{00.}\makebox[0pt][c]{/}\hphantom{0K} & 19 & 21 & 2 & \hphantom{00.}\makebox[0pt][c]{/}\hphantom{0K} & 42$^{\dagger}$ & 42 \\
  Articraft-10K~\cite{zhou2026articraft} & Articraft SDK & Agent & 10.0K & \hphantom{00.}\makebox[0pt][c]{/}\hphantom{0K} & 1.9K & 2.2K & 5.9K & \hphantom{00.}\makebox[0pt][c]{/}\hphantom{0K} & 10.0K & 250 \\
  3DCodeBench~\cite{gao20263dcodebench} & Blender Python & Generator & 12.7K & \hphantom{00.}\makebox[0pt][c]{/}\hphantom{0K} & 47 & 51 & 7 & 107 & 212$^{\dagger}$ & 212 \\
  RFW-A~\cite{lyu2026rfwa} & URDF & Generator & 402K & \hphantom{00.}\makebox[0pt][c]{/}\hphantom{0K} & 151 & 115 & 265 & \hphantom{00.}\makebox[0pt][c]{/}\hphantom{0K} & 531$^{\dagger}$ & 531 \\
  \midrule
  Sand3D~\cite{sand3d2026} & sand3d & Agent & 106K & 27.1K & \underline{14.7K} & \underline{21.0K} & \underline{39.1K} & \underline{2.9K} & 105K & \underline{8.0K} \\
  3DCodeVerse~\cite{gao20263dcodeverse} & 5 languages & Collected & 159K$^{\S}$ & 19.8K & 2.8K & 3.0K & 6.8K & 1.4K & 33.7K & 610 \\
  \midrule
  \dataset{} (ours) & \lang{} & Translated, Agent & \underline{617K} & 242K & \textbf{29.6K} & \textbf{41.0K} & \textbf{55.8K} & \textbf{17.6K} & \underline{386K} & \textbf{19.8K} \\
  \bottomrule
  \end{tabular}
  \caption{\textbf{3D program datasets under one counting protocol.} Skeletons / Generators: distinct program structures among each dataset's released programs. Categories: the object types each labels or names; part categories are not counted. $^{\dagger}$One per generator; $^{\ddagger}$Parentheses represents its curated subset, which is one of our sources.
  $^{\S}$Object programs only. Bold: largest; underlined: second; /: none.}
  \label{tab:datasets}
\end{table*}

\paragraph{Program Design.}
\lang{} is a functional geometry language embedded in Python and executed in Blender~\cite{blender}.
The program is built from one vocabulary of 86 \textbf{\textit{words}}, each corresponding to a callable function.
These words are grouped into 11 \textit{\textbf{families}}, covering operations from CAD features, mesh modification, and procedural modeling (\cref{fig:geofunc}).
A typical program consists of three parts: \textbf{(a)} named constants that hold the parameters, \textbf{(b)} helper functions for steps that are reused, and \textbf{(c)} a \texttt{geometry()} entry point that calls them and returns the final shape.

\paragraph{Functionality.}
In \lang{}, every word is a pure function, and words are composed by explicitly passing returned values to subsequent calls.
For example, \texttt{cut} takes a base mesh and a collection of cutting meshes and returns their Boolean difference.
Each word returns a new value without modifying its inputs, and its behavior is specified by explicit arguments instead of Blender's current selection or editing mode.
Geometries can be selected based on tags and geometric properties, ensuring effective local editing.

\paragraph{Canonicalization.}
To make these programs consistent as prediction targets, \lang{} further normalizes every program into a canonical text.
Each construct has exactly one spelling, keeping argument order, keyword usage, and number formatting consistent. It helps the model focus on learning the mapping from programs to images and geometry, rather than differences in syntax or stylistic variations. Each word is a fixed composition of Blender operations with every input pinned, which makes execution deterministic.

\paragraph{Translation.}
To incorporate existing program corpora into this execution framework, we translate heterogeneous programs into \lang{} while preserving named parameters, helper functions, loops, and construction dependencies.
We retain only translations that execute successfully and reproduce the source geometry within the prescribed tolerance; programs containing unsupported source operations or failing these checks are excluded.

\paragraph{Comparison with Other Languages.}
\cref{fig:geofunc} compares \lang{} with six other languages on the same objects.
Under the token-counting protocol of Sand3D~\cite{sand3d2026},
GeoFunc substantially reduces program length relative to several general-purpose languages and has the lowest median number of operation calls.
GeoFunc not only supports CAD features but also provides advanced operations for organic modeling, while maintaining consistent stateless operations to further facilitate model learning.

\section{\dataset{} and \bench{}}
\label{sec:data}

\paragraph{Data sources.}
\dataset{} contains 617K image--3D--code triplets, obtained in two ways (\cref{fig:data}, top).
\emph{Public data translation} contributes 521K objects: programs from 24 public datasets in 12 formats (listed in \cref{tab:suppl_sources}), including DeepCAD~\cite{wu2021deepcad}, Fusion 360 Gallery~\cite{willis2021fusion360}, CADFS~\cite{pyatov2026cadfs}, Zero-to-CAD~\cite{ataei2026zerotocad}, CADEvolve~\cite{elistratov2026cadevolve}, BlendNet~\cite{du2024blenderllm}, MeshCoder~\cite{dai2026meshcoder}, Articraft~\cite{zhou2026articraft}, Infinigen~\cite{raistrick2023infinigen}, RFW-A~\cite{lyu2026rfwa} and Sand3D~\cite{sand3d2026}, are translated into \lang{} (\cref{sec:geofunc}).
\emph{Agentic data synthesis} contributes 96K objects along three routes: an agent writes one program per text prompt, one program per image, or a parametric generator per object family that is then sampled.
Agent-written programs introduce 11.9K of the 19.8K categories, extending coverage well beyond public code.

\paragraph{Construction pipeline.}
Every program is transformed into the canonical \lang{} format, which includes normalized dimensions, numeric literals with fixed precision, and a standardized syntax. The program is then executed and verified; it is kept only if its mesh lies within a Chamfer distance of 0.02 of the source geometry. The mesh is rendered from a canonical viewpoint, screened for duplicates and test leakage, and labeled into a 3-level taxonomy (\cref{fig:data}, middle).
We hold out 5k items for the validation set and 10k items for the test set (with a fixed 2,000-item subset serving as CAS-Bench), covering various subdomains, categories, and levels of program complexity. We have removed from the training set those training objects whose geometric shapes were nearly identical to those in the test set, and strictly excluded the official test sets from all data sources.

\paragraph{Taxonomy and statistics.}
Each object carries a three-level label of domain, subdomain and category (\cref{fig:data}, bottom).
The five domains are mechanical parts (PART), architecture and furniture (ARCH), household and personal items (ITEM), equipment and vehicles (EQPT), and organic and natural forms (ORGA).
PART, 60\% of the objects, is subdivided by the Opitz classification~\cite{opitz1970workpieces} into rotational, flat, long and cubic parts. The other four domains are subdivided by use into 18 subdomains and 19.8K categories. We characterize complexity through program token length and mesh face count, with medians of 511 tokens and 1.5K faces, respectively. Our \dataset{} also has 386K program skeletons (\cref{tab:datasets}), significantly higher than the existing comprehensive datasets 3DCodeVerse~\cite{gao20263dcodeverse} and Sand3D~\cite{sand3d2026}, demonstrating data diversity across various domains.

\section{\model{}: Learning the Alignment}
\label{sec:model}

\begin{figure}[t]
  \centering
  \includegraphics[width=0.95\linewidth]{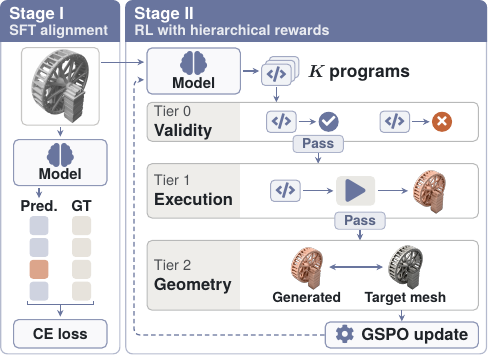}
  \caption{\textbf{Learning the alignment.} \emph{Stage~I} fine-tunes \model{} on image--program pairs of \dataset{} with a token-level cross-entropy loss.
  \emph{Stage~II} refines it using RL with three gated reward tiers and updates the policy with GSPO.}
  \label{fig:model}
\end{figure}

\begin{table*}[t]
  \centering
  \small
  \setlength{\tabcolsep}{4.5pt}
  \definecolor{tabunranked}{gray}{0.4}
  \definecolor{tabgroup}{HTML}{E2E7F0}
  \newcommand{\tabgroupgap}{0.5\belowrulesep}
  \newcommand{\tabgroupstrut}{\rule[-\dimexpr\dp\strutbox+0.5\belowrulesep-\tabgroupgap\relax]{0pt}{\dimexpr\ht\strutbox+\dp\strutbox+\belowrulesep-\tabgroupgap-\tabgroupgap\relax}}
  \begin{tabular}{@{}l l cccc ccccc@{}}
  \toprule
   & & \multicolumn{4}{c}{Overall} & \multicolumn{5}{c}{Success by domain\,$\uparrow$} \\
  \cmidrule(lr){3-6}\cmidrule(l){7-11}
  Method & Input & Exec\,$\uparrow$ & Succ.\,$\uparrow$ & F@0.02\,$\uparrow$ & IoU-s.\,$\uparrow$ & PART & ARCH & ITEM & EQPT & ORGA \\
  \specialrule{\lightrulewidth}{\aboverulesep}{\tabgroupgap}
  \rowcolor{tabgroup}[0pt][0pt]\multicolumn{11}{@{}l@{}}{\tabgroupstrut\emph{Proprietary Models (Blender Python)}} \\
  \addlinespace[\tabgroupgap]
  GPT-6 Astra & 1 image & 98.9 & 47.5 & 57.9 & \underline{51.5} & \underline{53.5} & 39.8 & 47.8 & \underline{45.6} & 16.2 \\
  GPT-5.6 Sol & 1 image & 99.0 & 23.9 & 42.6 & 40.2 & 25.7 & 18.8 & 26.6 & 26.0 & 5.4 \\
  Claude Opus 5.5 & 1 image & \textbf{99.8} & 36.0 & 50.9 & 46.4 & 40.7 & 31.0 & 33.6 & 35.8 & 11.7 \\
  Claude Fable 5.1 & 1 image & 99.0 & 29.3 & 45.3 & 41.7 & 33.5 & 23.0 & 29.6 & 28.1 & 9.0 \\
  Gemini 4 Argon & 1 image & 88.8 & 44.3 & 52.9 & 47.3 & 49.9 & 46.0 & 36.2 & 42.9 & 16.2 \\
  \specialrule{\lightrulewidth}{\aboverulesep}{\tabgroupgap}
  \rowcolor{tabgroup}[0pt][0pt]\multicolumn{11}{@{}l@{}}{\tabgroupstrut\emph{Open-sourced VLMs (Blender Python)}} \\
  \addlinespace[\tabgroupgap]
  Gemma 4 31B & 1 image & 84.3 & 13.8 & 29.4 & 27.5 & 16.7 & 10.3 & 12.3 & 13.0 & 2.7 \\
  Muse Glimmer 30B & 1 image & 72.5 & 9.0 & 22.5 & 21.3 & 10.2 & 6.5 & 7.3 & 10.9 & 2.7 \\
  Qwen3.8-27B & 1 image & 92.6 & 12.1 & 29.8 & 28.6 & 13.3 & 6.1 & 14.9 & 13.3 & 3.6 \\
  Qwen3.5-4B & 1 image & 1.1 & 0.0 & 0.1 & 0.2 & 0.0 & 0.0 & 0.0 & 0.0 & 0.0 \\
  \specialrule{\lightrulewidth}{\aboverulesep}{\tabgroupgap}
  \rowcolor{tabgroup}[0pt][0pt]\multicolumn{11}{@{}l@{}}{\tabgroupstrut\emph{Domain Code Models (CadQuery Python)}} \\
  \addlinespace[\tabgroupgap]
  CAD-Coder & 1 image$^\ast$ & 88.5 & 17.6 & 30.8 & 29.4 & 25.8 & 12.3 & 10.6 & 10.1 & 0.0 \\
  \textcolor{tabunranked}{cadrille$^\dagger$} & \textcolor{tabunranked}{4 GT views} & \textcolor{tabunranked}{99.8} & \textcolor{tabunranked}{72.8} & \textcolor{tabunranked}{79.0} & \textcolor{tabunranked}{67.5} & \textcolor{tabunranked}{88.1} & \textcolor{tabunranked}{57.9} & \textcolor{tabunranked}{58.8} & \textcolor{tabunranked}{68.9} & \textcolor{tabunranked}{20.7} \\
  \textcolor{tabunranked}{CADEvolve$^\dagger$} & \textcolor{tabunranked}{8 GT views} & \textcolor{tabunranked}{97.3} & \textcolor{tabunranked}{70.5} & \textcolor{tabunranked}{76.3} & \textcolor{tabunranked}{68.6} & \textcolor{tabunranked}{89.1} & \textcolor{tabunranked}{57.1} & \textcolor{tabunranked}{49.2} & \textcolor{tabunranked}{63.0} & \textcolor{tabunranked}{16.2} \\
  \specialrule{\lightrulewidth}{\aboverulesep}{\tabgroupgap}
  \rowcolor{tabgroup}[0pt][0pt]\multicolumn{11}{@{}l@{}}{\tabgroupstrut\emph{3D Generators (a mesh, no program)}} \\
  \addlinespace[\tabgroupgap]
  TRELLIS & 1 image & / & 29.9 & 48.5 & 36.1 & 32.5 & 21.8 & 43.2 & 23.1 & 11.7 \\
  TRELLIS.2 & 1 image & / & \underline{48.6} & \underline{59.7} & 47.2 & 50.5 & \underline{49.4} & \underline{52.8} & 43.8 & \underline{34.2} \\
  SAM 3D Objects & 1 image & / & 42.4 & 54.4 & 40.9 & 45.9 & 41.0 & 46.5 & 37.6 & 18.0 \\
  \midrule
  \model{} (ours) & 1 image & \underline{99.7} & \textbf{80.7} & \textbf{82.4} & \textbf{70.0} & \textbf{84.9} & \textbf{83.5} & \textbf{81.1} & \textbf{78.5} & \textbf{41.9} \\
  \bottomrule
  \end{tabular}
  \caption{\textbf{Main results on \bench{}} (2,000 items; failures count as 0). Exec: programs that execute. Succ.: items within a Chamfer distance of 0.02. F@0.02: F-score at $\tau=0.02$. IoU-s.: volumetric IoU on a $64^3$ grid. The last five columns give the success rate per domain (\cref{sec:data}). $^\ast$Rendered in CAD-Coder's style. $^\dagger$Reads 4 or 8 rendered images (including depth maps for CADEvolve); not ranked (gray). Bold: best; underline: second best.}
  \label{tab:results}
\end{table*}

\paragraph{Problem formulation.}
Given an image $I$ of a shape $M^\star$, we seek a policy $\pi_\theta$ whose program $P\sim\pi_\theta(\cdot\mid I)$ rebuilds the shape when run by the executor $E$, $E(P)\approx M^\star$; we call this property visual--geometric alignment.
Agents pursue it at test time by rendering $E(P_t)$, comparing it with $I$ and revising, $P_{t+1}=\mathcal{A}\bigl(I,P_t,E(P_t)\bigr)$, at a cost that grows with the number of rounds.
We instead learn the alignment in two stages (\cref{fig:model}), supervised fine-tuning and RL on the expected reward (\cref{eq:reward}) over the training set $\mathcal{D}$,
\begin{equation}
  J(\theta)=\mathbb{E}_{(I,M^\star)\sim\mathcal{D}}\,\mathbb{E}_{P\sim\pi_\theta(\cdot\mid I)}\bigl[R(P)\bigr],
  \label{eq:objective}
\end{equation}
and generate in a single pass.

\paragraph{Stage I: supervised alignment.}
\model{} builds on Qwen3.5-4B~\cite{qwen2026qwen35}, a vision--language model with a vision encoder, a projector and a language model.
We fine-tune all of its parameters on the image--program pairs $(I,P^\star)$ of \dataset{} with the token-level cross-entropy $\mathcal{L}_{\mathrm{SFT}}=-\sum_{t}\log\pi_\theta(p^\star_t\mid p^\star_{<t},I)$.

\begin{figure}[t]
  \centering
  \includegraphics[width=\linewidth]{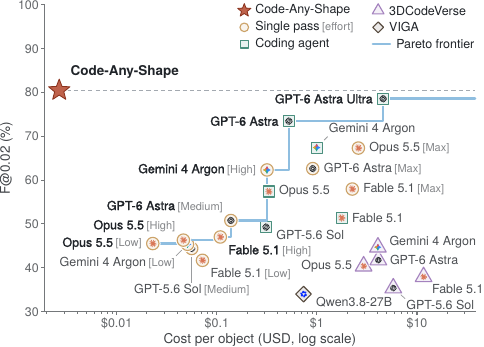}
  \caption{\textbf{Accuracy versus cost} on 20 test items of \bench{} (four per domain): F@0.02 against marginal inference cost per object. Shapes give the method, brackets the reasoning effort, and unmarked runs use default settings. The blue line is the Pareto frontier of prior methods, the dashed line \model{}'s level. Costs: official API list prices or \$1.09 per GPU-hour.}
  \label{fig:frontier}
\end{figure}

\paragraph{Stage II: RL with hierarchical rewards.}
Supervision scores a prediction by its tokens rather than by the shape it builds, so Stage~II maximizes \cref{eq:objective}.
For each training image, the policy samples $K$ programs, each rewarded through three gated tiers, validity, execution and geometry (\cref{fig:model}):
\begin{equation}
  R(P)=\begin{cases}
    0 & \text{if $P$ is invalid},\\
    r_{\mathrm{e}}-\ell(P) & \text{if $E(P)$ fails},\\
    r_{\mathrm{g}}+(1-r_{\mathrm{g}})\,g(d)-\ell(P) & \text{otherwise},
  \end{cases}
  \label{eq:reward}
\end{equation}
where $P$ is invalid if truncated or unparsable, $E(P)$ fails if it errs, times out or is empty, $d$ is the Chamfer distance of $E(P)$ to $M^\star$, and $r_{\mathrm{e}}=0.06<r_{\mathrm{g}}=0.1$, so building nothing earns less than any scored shape.
The geometry score is log-linear in $d$, through $u=\log(d_{\max}/d)/\log(d_{\max}/d_{\min})$, 0 at $d_{\max}=0.3$ and 1 at $d_{\min}=0.0025$, with a bonus $\beta=0.1$ below the success threshold $\tau=0.02$:
\begin{equation}
  g(d)=(1-\beta)\,h\,\mathrm{clip}(u,0,1)+\beta\,\mathbf{1}[d<\tau],
  \label{eq:geometry}
\end{equation}
where $h=0.5$ if the 95th-percentile distance from $M^\star$ to $E(P)$ exceeds 0.25, a missing part, and 1 otherwise.
Where a ground-truth program $P^\star$ exists, the length penalty
\begin{equation}
  \ell(P)=\lambda\,\mathrm{clip}\Bigl(\frac{|P|/|P^\star|-\rho}{\rho},0,1\Bigr)
  \label{eq:length}
\end{equation}
charges only tokens beyond $\rho=1.5$ times its length, with $\lambda=0.1$; otherwise $\ell=0$, so the tiers need only a target mesh.
We optimize with GSPO~\cite{zheng2025gspo}, a sequence-level variant of GRPO~\cite{shao2024deepseekmath}: a sample's advantage is its reward minus its group's mean, and its length-normalized likelihood ratio is clipped per sequence.
The execute-and-compare feedback that agents collect for every object at test time is thus spent once, during training.

\begin{figure}[t]
  \centering
  \includegraphics[width=\linewidth]{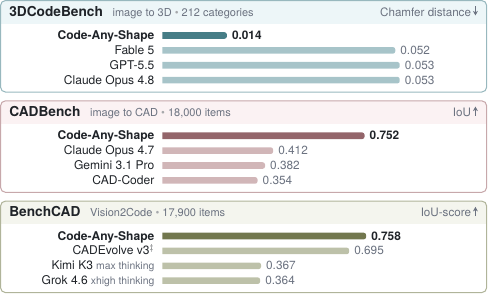}
  \caption{\textbf{External benchmarks.} \model{} against the three strongest prior entries of each benchmark on its headline geometric metric, computed with the benchmark's own code. Prior entries read each benchmark's own input; \model{} reads one untextured render. $^\ddagger$From the BenchCAD paper.}
  \label{fig:external}
\end{figure}

\paragraph{Implementation.}
Both stages run on 8 NVIDIA A100 GPUs: Stage~I for 3 epochs on the 602K training triplets (batch size 32, learning rate $10^{-5}$), and Stage~II for 200 iterations (batches of 256 images with $K=8$ samples, learning rate $10^{-6}$).
More details are in \cref{sec:suppl_train}.

\section{Experiments}
\label{sec:exp}
We conduct comprehensive experiments to evaluate the performance and potential of our model, \model{}.
We first illustrate the experiment setup in \cref{sec:setup}.
\cref{sec:main} shows the model performance, while \cref{sec:frontier} highlights the efficiency, followed by an ablation study (\cref{sec:ablation}) and application discussion (\cref{sec:applications}).

\subsection{Setup}
\label{sec:setup}

\paragraph{Benchmarks and metrics.}
We evaluate on the 2,000-item subset of \bench{} and on three external benchmarks: 3DCodeBench~\cite{gao20263dcodebench}, CADBench~\cite{doris2026cadbench} and BenchCAD~\cite{zhang2026benchcad}.
Each predicted program is executed, and its mesh is compared with the ground truth without alignment: both meshes are centered and scaled to a unit longest edge.
The primary metric is the success rate (Succ.), the share of items with a Chamfer distance below 0.02.
We also report the execution rate (Exec), the F-score~\cite{tatarchenko2019fscore} at 0.02 (F@0.02) and the volumetric IoU on a $64^3$ grid (IoU-s.); failures score 0.

\begin{figure*}[t]
  \centering
  \includegraphics[width=\linewidth]{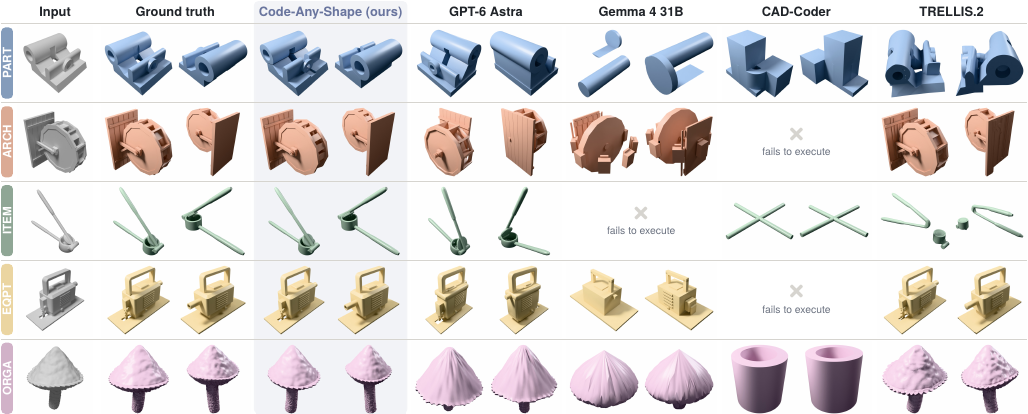}
  \caption{\textbf{Qualitative comparison} on one test item per domain, against the strongest single-image method of each group of \cref{tab:results}. Each shape is shown from the input view and from behind. \model{} is closer to the ground-truth shape for all these objects.
  }
  \label{fig:qualitative}
\end{figure*}

\paragraph{Baselines.}
\cref{tab:results} compares four groups.
(1)~\emph{Proprietary models} (GPT-6 Astra~\cite{openai2026gpt6astra}, GPT-5.6 Sol~\cite{openai2026gpt56}, Claude Opus 5.5~\cite{anthropic2026opus55}, Claude Fable 5.1~\cite{anthropic2026fable51} and Gemini 4 Argon~\cite{google2026gemini4argon}) write Blender Python, their strongest language, in a single turn without tools.
(2)~\emph{Open-sourced VLMs} (Gemma 4 31B~\cite{gemmateam2026gemma4}, Muse Glimmer 30B~\cite{museglimmerteam2026museglimmer30b}, Qwen3.8-27B~\cite{qwen2026qwen38} and our base model Qwen3.5-4B~\cite{qwen2026qwen35}) do the same with thinking enabled.
(3)~\emph{Domain code models} (CAD-Coder~\cite{doris2026cadcoder}, cadrille~\cite{kolodiazhnyi2025cadrille} and CADEvolve~\cite{elistratov2026cadevolve}) run their released code; cadrille and CADEvolve, built for multi-view input, solve fewer than 4\% of the items from one image, so they receive four and eight ground-truth renders.
(4)~\emph{3D generators} (TRELLIS~\cite{xiang2025trellis}, TRELLIS.2~\cite{xiang2026trellis2} and SAM 3D Objects~\cite{chen2026sam3d}) output only a mesh.
\cref{sec:frontier} adds render-and-compare \emph{agents}: the proprietary models in their vendors' coding agents, the 3DCodeVerse harness~\cite{gao20263dcodeverse} and VIGA~\cite{yin2026viga}.

\subsection{Main Results}
\label{sec:main}

On \bench{} (\cref{tab:results}), \model{} recovers 80.7\% of the shapes from a single image within a Chamfer distance of 0.02 and leads all single-image methods in every domain.

\paragraph{General-purpose models.}
The strongest proprietary model, GPT-6 Astra, succeeds on 47.5\% of the items, 33.2 points below \model{} (95\% CI [30.9, 35.4]), although 98.9\% of its programs execute: such models write valid code but miss the geometry.
Open-sourced VLMs stay below 14\%, and Qwen3.5-4B, the model we start from, solves none of the items, so the ability of \model{} comes from training on \dataset{}.

\paragraph{CAD models.}
CAD-Coder, the only domain model that works from a single image, reaches 17.6\%, and at most 12.3\% outside mechanical parts.
Given four and eight ground-truth renders, cadrille and CADEvolve still trail \model{} by 8.0 and 10.3 points (paired 95\% CIs [5.8, 10.0] and [8.1, 12.5]); they lead only on mechanical parts, their training domain (88.1\% and 89.1\% vs.\ 84.9\%), and trail by 10 to 32 points elsewhere.

\paragraph{3D generators.}
The best 3D generator, TRELLIS.2, succeeds on 48.6\% of the items.
Much of this gap is orientation, since generated meshes come in their own frame: when every prediction is rotated to the best of 24 axis-aligned orientations, an oracle that uses the ground truth, TRELLIS.2 reaches 78.7\% and \model{} 81.2\% (\cref{tab:suppl_rot24}).
\model{} thus matches the best mesh generator while producing a program (\cref{sec:applications}).

\subsection{Cost and External Benchmarks}
\label{sec:frontier}

\paragraph{Accuracy versus cost.}
\cref{fig:frontier} compares single passes and agents on 20 subset test items.
Rendering and revising helps every proprietary model: GPT-6 Astra improves from 50.8 F@0.02 in a single pass to 73.4 as a coding agent (\$0.52 per object) and to 78.5 in Ultra mode (\$4.58).
\model{} scores 80.5 at \$0.0027: it is on par with the two GPT-6 Astra agents (7.0 points higher, 95\% CI [$-0.3$, 15.4], and 1.9 points higher, [$-4.5$, 8.5]) at 1/197 and 1/1,721 of their cost.
Every other run scores 13 to 47 points lower at 9 to 4,367 times the cost.
\model{} answers in 9\,s, the coding agents in 2 to 22 minutes.

\paragraph{External benchmarks.}
On three external leaderboards (\cref{fig:external}; all entries are in \cref{sec:suppl_external}), \model{} reads one untextured render and decodes greedily.
On 3DCodeBench, its Chamfer distance is 0.014, against 0.052 for the best entry, which reads four textured views; it does not lead on the three metrics that also score appearance.
On the image-to-CAD track of CADBench, its IoU of 0.752 exceeds the best entry's 0.412 and stays at 0.751 without the 951 items whose design also occurs in our training data.
On BenchCAD, whose part families do not overlap our data, its IoU-score of 0.758 exceeds every reported score (at most 0.747), even of models trained on it (0.744).

\subsection{Ablations and Analysis}
\label{sec:ablation}

\begin{table}[t]
  \centering
  \small
  \setlength{\tabcolsep}{3pt}
  \definecolor{tabunranked}{gray}{0.4}
  \begin{tabular*}{\linewidth}{@{\extracolsep{\fill}}ccccccc@{}}
  \toprule
  \multicolumn{4}{c}{Setting} & \multicolumn{3}{c}{\bench{} (\%)} \\
  \cmidrule(r){1-4}\cmidrule(l){5-7}
  Data & SFT & RL & BoN & Exec\,$\uparrow$ & Succ.\,$\uparrow$ & F@0.02\,$\uparrow$ \\
  \midrule
  100\% & \yes &  &  & 96.8 & 75.1 & 78.4 \\
  50\% & \yes &  &  & 95.7 & 68.3 & 72.7 \\
  25\% & \yes &  &  & 95.1 & 60.6 & 68.1 \\
  10\% & \yes &  &  & 92.7 & 48.6 & 58.1 \\
  \midrule
  100\% & \yes & \yes &  & \textbf{99.7} & \textbf{80.7} & \textbf{82.4} \\
  \midrule
  \textcolor{tabunranked}{100\%} & \textcolor{tabunranked}{\yes} &  & \textcolor{tabunranked}{\yes} & \textcolor{tabunranked}{100.0} & \textcolor{tabunranked}{88.3} & \textcolor{tabunranked}{88.7} \\
  \textcolor{tabunranked}{100\%} & \textcolor{tabunranked}{\yes} & \textcolor{tabunranked}{\yes} & \textcolor{tabunranked}{\yes} & \textcolor{tabunranked}{100.0} & \textcolor{tabunranked}{89.5} & \textcolor{tabunranked}{88.8} \\
  \bottomrule
  \end{tabular*}
  \caption{\textbf{Ablations} on \bench{} (metrics of \cref{tab:results}). Data: share of the training data used for SFT. BoN: best of 8 samples per item, picked with the ground truth (an oracle; gray, not ranked).}
  \label{tab:ablation}

\end{table}

\paragraph{Data scale.}
We fine-tune the same model on nested subsets of the training data (\cref{tab:ablation}).
Success rises steadily, from 48.6\% with a tenth of the data to 75.1\% with all of it.
The last doubling still adds 6.8 points, mostly on unseen program structure (8.2 points, against 3.1 on the others).

\paragraph{Reinforcement learning.}
RL raises the success rate from 75.1\% to 80.7\% and the execution rate from 96.8\% to 99.7\%.
The gain of 5.6 points (95\% CI [4.1, 7.1]) concentrates on unseen program structure (7.6 points, against 0.5 on seen structure).
RL also shortens the generated programs, from 844 to 532 tokens on average.

\paragraph{Test-time sampling.}
Sampling leaves headroom: an oracle that keeps the best of 8 samples per item reaches 88.3\% for the SFT model and 89.5\% after RL (\cref{tab:ablation}, gray).
RL moves a single pass toward this ceiling: the items solved by all 8 samples grow from 888 to 1,298.

\begin{figure}[t]
  \centering
  \includegraphics[width=\linewidth]{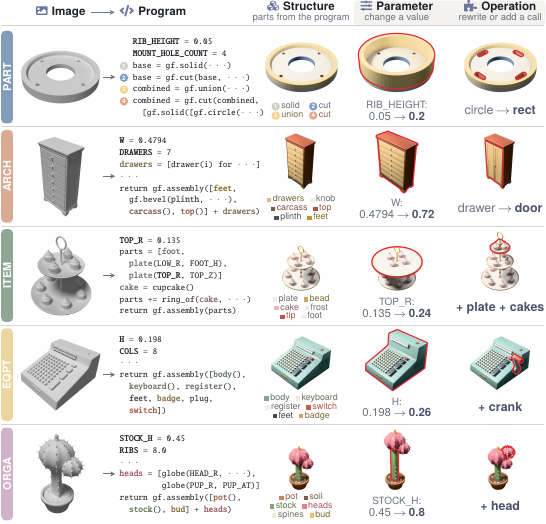}
  \caption{\textbf{Structure and editing.} \emph{Structure:} build steps or parts are read from the program and named after the variables or functions that build them. \emph{Parameter} and \emph{Operation:} an edit changes a value, or rewrites or adds a call; red outlines mark the change.}
  \label{fig:applications}
\end{figure}

\paragraph{Failure analysis.}
Only 0.3\% of the predictions yield no mesh; 14.7\% are near misses with a Chamfer distance between 0.02 and 0.05, and 4.3\% are farther off.
Accuracy decreases with program length, from 96.3\% for ground-truth programs of at most 128 tokens to 62.9\% beyond 2,048 tokens.
On the 72\% of items with unseen program structure, \model{} succeeds on 76.7\%, against 91.0\% on the others.
\cref{fig:qualitative} shows the qualitative comparison results on the test set, where Code-Any-Shape recovers the precise geometric shapes while other methods struggle or fail.

\subsection{Applications}
\label{sec:applications}

A program exposes the parts and parameters that define a shape (\cref{fig:applications}).
\emph{Part structure.} Parts are read from the program rather than segmented from a mesh: they are the members of its assemblies, named after the variables and functions that build them, such as the drawers, knobs and carcass of the chest.
\emph{Editing.} An edit changes a few lines and re-executes the program: a changed dimension propagates to everything derived from it (the drawers widen with the chest), and a rewritten or added call changes the design (round holes become slots, the drawers two doors).

\section{Conclusion}
\label{sec:conclusion}

We presented \model{}, a vision--language model that generates a 3D program from a single image in one forward pass, together with \lang{}, a unified geometry language, and \dataset{}, 617K execution-verified image--3D--code triplets.
\model{} surpasses frontier proprietary models and specialized CAD models in geometric accuracy and matches render-and-compare agents at a fraction of their cost: the alignment between images and programs can be learned rather than searched for at test time.

\paragraph{Limitations.}
\model{} is trained and evaluated on rendered, untextured images of single objects, and its programs describe geometry only.
Long programs and organic shapes remain challenging; photographs, random camera poses, multi-view input, and scenes are left for future work.

{
    \small
    \bibliographystyle{ieeenat_fullname}
    \bibliography{main}
}

\clearpage
\appendix
\addtocontents{toc}{\protect\setcounter{tocdepth}{1}}
\setcounter{dbltopnumber}{3}
\renewcommand{\dblfloatpagefraction}{0.85}
\renewcommand{\floatpagefraction}{0.85}
\maketitlesupplementary
\noindent
\Cref{sec:suppl_lang,sec:suppl_data,sec:suppl_train} detail \lang{}, \dataset{} and the training, inference and prompts of \model{}.
\Cref{sec:suppl_scaling} shows that success grows log-linearly with the training data, while the gains from larger base models shrink above 4B parameters.
\Cref{sec:suppl_bench,sec:suppl_results,sec:suppl_qual} define \bench{} and its metrics, and add quantitative and qualitative results on it: \model{} leads every single-image method at every distance threshold, and RL helps most on long programs and on program structures unseen in training.
\Cref{sec:suppl_external} gives the full results on the three external benchmarks, where \model{} ranks first on each.
The ablations (\cref{sec:suppl_ablations}) show that CAD data also help the other domains, that \lang{} outperforms Blender Python as the output language, and that RL needs geometric feedback.
\Cref{sec:suppl_color} transfers \model{} to color images with a small amount of data.
Finally, \cref{sec:suppl_nearest} shows that \model{} does not rely on memorization or retrieval of training shapes but achieves reasonable generalization.

\tableofcontents

\section{\lang{}}
\label{sec:suppl_lang}

\begin{table*}[t]
  \centering
  \small
  \setlength{\tabcolsep}{5pt}
  \begin{tabularx}{\linewidth}{@{}l r L@{}}
  \toprule
  Family & \# & Words \\
  \midrule
  2-D profiles & 15 & \texttt{line}, \texttt{arc}, \texttt{circle}, \texttt{rect}, \texttt{polygon}, \texttt{superellipse}, \texttt{ellipse}, \texttt{spline}, \texttt{text}, \texttt{round\_corners}, \texttt{offset2d}, \texttt{union2d}, \texttt{cut2d}, \texttt{intersect2d}, \texttt{buffer2d} \\
  3-D paths & 4 & \texttt{bezier}, \texttt{qbezier}, \texttt{helix}, \texttt{spiral} \\
  Profile to solid & 8 & \texttt{solid}, \texttt{lathe}, \texttt{sweep}, \texttt{tube}, \texttt{loft}, \texttt{fill}, \texttt{fill\_grid}, \texttt{hole} \\
  Primitives & 10 & \texttt{box}, \texttt{cylinder}, \texttt{cone}, \texttt{sphere}, \texttt{icosphere}, \texttt{torus}, \texttt{grid}, \texttt{mesh}, \texttt{circle\_ring}, \texttt{isosurface} \\
  Combine, repeat & 13 & \texttt{place}, \texttt{assembly}, \texttt{union}, \texttt{cut}, \texttt{intersect}, \texttt{hull}, \texttt{weld}, \texttt{flip}, \texttt{mirror}, \texttt{array}, \texttt{polar}, \texttt{instances}, \texttt{scatter} \\
  Edges, shells & 5 & \texttt{fillet}, \texttt{bevel}, \texttt{chamfer}, \texttt{shell}, \texttt{thicken} \\
  Modifiers & 11 & \texttt{subsurf}, \texttt{bend}, \texttt{taper}, \texttt{twist}, \texttt{curve\_deform}, \texttt{remesh}, \texttt{smooth}, \texttt{displace}, \texttt{ripple}, \texttt{blend}, \texttt{triangulate} \\
  Mesh edits & 9 & \texttt{attr}, \texttt{delete}, \texttt{extrude}, \texttt{bisect}, \texttt{subdivide}, \texttt{bridge}, \texttt{parts}, \texttt{scale\_elements}, \texttt{orient} \\
  Queries & 4 & \texttt{bounds}, \texttt{count}, \texttt{distance2d}, \texttt{loops2d} \\
  Fields, noise & 2 & \texttt{deform}, \texttt{noise} \\
  Low-level access & 5 & \texttt{vertices}, \texttt{with\_vertices}, \texttt{raycast}, \texttt{island}, \texttt{modify} \\
  \midrule
  Selectors (\texttt{gf.sel}) & 16 & \texttt{all}, \texttt{tag}, \texttt{role}, \texttt{seam}, \texttt{between}, \texttt{parallel}, \texttt{perpendicular}, \texttt{normal}, \texttt{extreme}, \texttt{sharp}, \texttt{circular}, \texttt{boundary}, \texttt{loose}, \texttt{grow}, \texttt{edges\_of}, \texttt{where} \\
  \bottomrule
  \end{tabularx}
  \caption{\textbf{The \lang{} vocabulary:} the 86 words in the 11 families of the language reference, all of which occur in \dataset{}, and the predicates of the selector namespace, which are not counted as words. \cref{fig:geofunc} draws queries and low-level access as one card.}
  \label{tab:suppl_vocab}
\end{table*}

\begin{table*}[t]
  \centering
  \footnotesize
  \setlength{\tabcolsep}{4pt}
  \begin{tabular}{@{}l l r ccc cc@{}}
  \toprule
  Language & Datasets & Objects & CAD & Organic & Stateless & Tokens & Operations \\
  \midrule
  FeatureScript & CADFS & 2{,}000 & \ding{52} & \ding{55} & \ding{55} & 7.71 [5.70, 10.58] & 9.50 [6.56, 14.60] \\
  Articraft SDK & Articraft-10K & 1{,}980 & \LEFTcircle & \ding{55} & \LEFTcircle & 2.06 [1.75, 2.46] & 2.41 [2.03, 2.79] \\
  Blender Python & BlendNet, Bioinspired3D & 2{,}601 & \LEFTcircle & \ding{52} & \ding{55} & 1.53 [1.40, 1.71] & 1.40 [1.20, 1.50] \\
  Sand3D & Sand3D programs & 2{,}000 & \ding{52} & \ding{55} & \LEFTcircle & 1.55 [1.12, 1.86] & 1.31 [0.78, 1.94] \\
  OpenSCAD & CodeCAD, Thingiverse & 3{,}986 & \LEFTcircle & \ding{55} & \ding{52} & 0.88 [0.75, 1.04] & 1.48 [1.26, 1.74] \\
  CadQuery & Zero-to-CAD, CADEvolve, CadQuarry, CADExpert & 8{,}000 & \ding{52} & \ding{55} & \LEFTcircle & 0.89 [0.73, 1.02] & 1.64 [1.36, 2.00] \\
  \midrule
  \lang{} (ours) & \dataset{} & & \ding{52} & \ding{52} & \ding{52} & 1 & 1 \\
  \bottomrule
  \end{tabular}
  \caption{\textbf{Language comparison on the same objects} (the numbers behind \cref{fig:geofunc}, bottom). Tokens and operations of the other language's program relative to the \lang{} program of the same object: median [quartiles] over the objects. Marks as in \cref{fig:geofunc}.}
  \label{tab:suppl_languages}
\end{table*}

\paragraph{Programs and values.}
A \lang{} program is Python text without imports: named constants, then helper functions, then a single \texttt{geometry()} function without arguments that returns a mesh or a group of parts.
It may use the words of the vocabulary (\texttt{gf.<word>}), the selector namespace \texttt{gf.sel}, \texttt{math}, vector and matrix values and a restricted set of Python built-ins; a linter rejects everything else before execution.
Values have seven types: \emph{profiles} (2D segments and closed loops in a sketch plane), \emph{paths} (3D curves), \emph{meshes}, \emph{groups} (parts that are not fused), \emph{selectors} (lazy predicates over faces, edges or vertices, evaluated by the operation that consumes them and free of element indices), \emph{fields} (lazy per-element expressions) and \emph{textures}.
\cref{tab:suppl_vocab} lists the vocabulary.
Expressiveness is layered: most programs need only the base words; further layers add field and node-level operations, numerical access to vertices, and, as guarded low-level access, mesh edits inside \texttt{gf.island} and generic modifiers through \texttt{gf.modify}.

\paragraph{Canonical form.}
One normalizer defines the canonical text, and every training program is a fixed point of it: dimensions are positional and options are keywords, default values are omitted, placements are written with \texttt{at}, \texttt{rotation} and \texttt{scale}, numbers carry at most four decimals, angles are in radians, and a canonical printer fixes the layout.
The structure of the source is kept (named constants, loops, helper functions and parametric parts), and a construct is never replaced by a literal table of its evaluated result.

\paragraph{Execution.}
Each word is a fixed composition of Blender operations (Geometry Nodes, modifiers, mesh operators and primitives) with every input pinned, so nothing is inherited from Blender's defaults; CAD words such as \texttt{fillet}, \texttt{chamfer}, \texttt{shell} and \texttt{loft} are fixed algorithms on meshes.
The executor resets Blender before each program, seeds every random generator from the program's key and runs single-threaded in a sandbox, under one runtime profile for training and evaluation.
A word that cannot build its result exactly raises an error instead of approximating it.
Every program can be exported as a self-contained Blender Python file.

\paragraph{Language comparison.}
\cref{tab:suppl_languages} gives the numbers behind \cref{fig:geofunc} (bottom).
For each language we take the datasets whose own programs exist for objects of \dataset{} and compare the two programs of the same object, for up to 2,000 objects per dataset.
Tokens are counted as Sand3D counts them~\cite{sand3d2026} (the o200k\_base tokenizer, code only), and operations are the calls a program makes.
Both are counted on the geometry of the other program: materials, joints, scene setup and export, which have no counterpart in \lang{}, are removed first.
The marks mean: \emph{CAD}, sketch-based solids with fillets, chamfers, shells and holes as operations; \emph{organic}, noise, displacement, scattering, field-driven deformation and subdivision; \emph{stateless}, every operation returns a new value, with no selection, mode or context state.
ProcFunc~\cite{raistrick2026procfunc} is not a row because no programs of the same objects exist in it.

\section{\dataset{}}
\label{sec:suppl_data}

\begin{table*}[t]
  \centering
  \small
  \setlength{\tabcolsep}{6pt}
  \begin{tabular}{@{}l l l r r@{}}
  \toprule
  Source & Source format & Domains & Objects & Test \\
  \midrule
  \multicolumn{5}{@{}l}{\emph{Public data translation: CAD histories and scripts}} \\
  CADFS~\cite{pyatov2026cadfs} & FeatureScript & PART & 104{,}899 & 838 \\
  DeepCAD~\cite{wu2021deepcad} & Command Sequence, FeatureScript & PART & 76{,}759 & 724 \\
  Zero-to-CAD~\cite{ataei2026zerotocad} & CadQuery & PART & 64{,}790 & 675 \\
  CADEvolve~\cite{elistratov2026cadevolve} & CadQuery & PART & 35{,}411 & 474 \\
  CodeCAD~\cite{fresacher2026codecad} & OpenSCAD & PART & 20{,}514 & 360 \\
  FutureCAD~\cite{li2026futurecad} & Command Sequence & PART & 20{,}006 & 365 \\
  CadQuarry~\cite{jennings2026cadquarry} & CadQuery & PART & 19{,}837 & 354 \\
  FllumaOne~\cite{zhan2026fllumaone} & Command Sequence & PART & 7{,}778 & 233 \\
  Fusion 360 Gallery~\cite{willis2021fusion360} & Command Sequence & PART & 5{,}410 & 210 \\
  Thingiverse~\cite{thingiverse} & OpenSCAD & PART & 3{,}914 & 158 \\
  FreeCAD documents~\cite{freecad2026library} & FreeCAD & PART & 3{,}277 & 146 \\
  WHUCAD~\cite{fan2025whucad} & CATIA & PART & 3{,}257 & 144 \\
  AutoMate~\cite{jones2021automate,sand3d2026} & Sand3D & PART & 2{,}671 & 134 \\
  CADExpert~\cite{niu2026cadexpert} & CadQuery & PART & 2{,}420 & 125 \\
  \midrule
  \multicolumn{5}{@{}l}{\emph{Public data translation: object programs and assets}} \\
  Objaverse~\cite{deitke2023objaverse,sand3d2026} & Sand3D & ARCH, ITEM, EQPT & 59{,}740 & 776 \\
  MeshCoder~\cite{dai2026meshcoder} & Blender Python & ARCH, ITEM & 28{,}873 & 371 \\
  RFW-A~\cite{lyu2026rfwa} & URDF & ARCH, ITEM, EQPT & 19{,}638 & 353 \\
  Infinigen~\cite{raistrick2023infinigen} & Geometry Nodes & ARCH, ITEM, ORGA & 19{,}159 & 340 \\
  Articraft~\cite{zhou2026articraft,sand3d2026} & Articraft SDK, Sand3D & ARCH, ITEM, EQPT & 8{,}684 & 215 \\
  BlendNet~\cite{du2024blenderllm} & Blender Python & ARCH, ITEM, EQPT, ORGA & 8{,}125 & 229 \\
  Objaverse-XL~\cite{deitke2023objaversexl} & .blend files & ARCH, ITEM, EQPT, ORGA & 2{,}653 & 131 \\
  SimReady~\cite{nvidia2026simready,sand3d2026} & Sand3D & ARCH, ITEM, EQPT, ORGA & 1{,}664 & 70 \\
  GitHub & Blender Python, .blend files & ARCH, ITEM, EQPT, ORGA & 1{,}355 & 94 \\
  Bioinspired3D~\cite{luu2026bioinspired123d} & Blender Python & ARCH, ITEM, EQPT, ORGA & 604 & 64 \\
  \midrule
  \multicolumn{5}{@{}l}{\emph{Agentic data synthesis (ours)}} \\
  Text to program & -- & ARCH, ITEM, EQPT, ORGA & 20{,}658 & 361 \\
  Text to generator & -- & ARCH, ITEM, EQPT & 19{,}603 & 400 \\
  Image to program & -- & ARCH, ITEM, EQPT, ORGA & 55{,}732 & 1{,}656 \\
  \midrule
  All & & & 617{,}431 & 10{,}000 \\
  \bottomrule
  \end{tabular}
  \caption{\textbf{Sources of \dataset{}.} Objects after translation, verification and screening (train, validation and test); Test: objects in \bench{}. Domains that hold at least 5\% of a source's objects are listed. Objaverse, SimReady, AutoMate and part of Articraft enter through the programs that Sand3D released for their objects.}
  \label{tab:suppl_sources}
\end{table*}

\paragraph{Sources.}
\cref{tab:suppl_sources} lists the 24 public datasets and the three agentic routes.
Large CAD corpora are capped and curated before translation, so that no single source dominates the parts.
In the agentic routes, a coding agent writes one program per text prompt (text to program), a parametric generator per object family described in a text prompt, sampled into many objects (text to generator), or one program per reference image (image to program).
The agents are a mix of GPT-6 Astra, Claude Opus 5.5 and Claude Fable 5.1.

\paragraph{Verification and rendering.}
A translated or agent-written program is kept only if it is canonical, executes and reproduces its source geometry: the Chamfer distance between its mesh and the source mesh, both normalized to a unit box, must be below 0.02.
Over the corpus, the median distance is 0.0015 and the 99th percentile 0.0073.
Each mesh is rendered as a $518\times518$ untextured image from one fixed viewpoint (azimuth 315$^\circ$, elevation 35$^\circ$).

\paragraph{Taxonomy.}
The five domains split into 22 subdomains: the four Opitz classes of mechanical parts~\cite{opitz1970workpieces}, with 27 part types computed from the mesh, and 18 subdomains by use for the other domains, with 19.8K categories.
Labels come from source metadata and rules where these exist and from a vision--language model for the remaining objects.

\paragraph{Counting protocol of \cref{tab:datasets}.}
Every dataset, ours included, is counted on its released programs by the same rules.
A skeleton is a program with its numbers, strings and own names masked and its repetitions collapsed.
A parametric generator counts once with all its samples: CADEvolve by its 7,945 released generators, MeshCoder by its 42, and 3DCodeBench and RFW-A by one generator per category; the samples of these generators in \dataset{} are counted the same way.
For Zero-to-CAD, the table gives the full release and, in parentheses, its curated release of 100K programs, which is the part we translate.
3DCodeVerse is counted on its 159K object programs; its other rows hold shaders, web pages and agent logs.
Each object is placed in one of the five domains by our label of the same object where we translate it, otherwise by its release's own labels, names or groups, and by hand for the 105 object and family names that none of these place; a skeleton found in several domains counts once, in the domain that holds most of its programs, so the domain columns add up to All, apart from rounding.
Categories are the object types that each release labels or names; Sand3D and \dataset{} are labeled on our taxonomy.

\paragraph{Licenses.}
Every object translated from a public dataset keeps the license of its source, and 7.9\% of all objects carry a non-commercial license; the objects of our agentic routes are released under CC BY 4.0.

\section{Implementation Details}
\label{sec:suppl_train}

\paragraph{Supervised fine-tuning.}
We fine-tune every parameter of Qwen3.5-4B (language model, projector and vision encoder) for 3 epochs on the 602,431 training triplets (477M target tokens, 56,478 steps of 32 samples).
The input is one $518\times518$ image and the target the canonical program, of at most 9,856 tokens.
We use AdamW ($\beta_1=0.9$, $\beta_2=0.95$, weight decay 0.1) with a learning rate of $10^{-5}$, 3\% warm-up, cosine decay and gradient clipping at 1.0, in bfloat16.
Training takes about one day on 8 NVIDIA A100 GPUs.

\paragraph{Reinforcement learning.}
RL starts from the fine-tuned model and updates all parameters with GSPO~\cite{zheng2025gspo} for 200 iterations.
Each iteration samples $K=8$ programs for each of 256 training images, so that 51,200 training images are used once.
The sampled programs run in sandboxed Blender workers and are rewarded by \cref{eq:reward,eq:geometry,eq:length}, with $d$ the Chamfer distance of \cref{eq:suppl_cd} and the missing-part check on the 95th percentile of $\delta(x,T)$ over $x\in Q^\star$; the length penalty applies from the first iteration.
The weight $\lambda=0.1$ is small next to the reward span $1-r_{\mathrm{g}}=0.9$ of scored shapes, and up to 2.1 times the length of $P^\star$ the penalty does not exceed the margin $r_{\mathrm{g}}-r_{\mathrm{e}}=0.04$, so in general the tiers keep their order (\cref{sec:model}).
Only longer programs can score below a short failing program (if their shape is far off) or below an invalid output (if they fail), which also discourages looping outputs.
A sample's advantage is its reward minus the mean reward of its group, without division by the standard deviation, and groups whose samples all receive the same reward are dropped.
The policy is updated in minibatches of 128 samples with a learning rate of $10^{-6}$, which follows a cosine schedule down to $5\times10^{-7}$ after 3 warm-up iterations, on 8 NVIDIA A100 GPUs.
Length-normalized sequence ratios are clipped to $[1-3\times10^{-4},\,1+4\times10^{-4}]$, with a dual clip at 3 for negative advantages; truncated importance weights, capped at 2, correct for the difference between the sampling engine and the trainer, and no KL term is used.

\paragraph{Inference.}
\model{} decodes at temperature 0.2 with top-$p$ 0.95 and at most 12,288 new tokens, and its results on \bench{} average two such decodes per item.
The external benchmarks and all rendered examples use one greedy decode, which gives the same success rate on \bench{} (difference 0.1 points, 95\% CI [$-0.8$, 0.9]).
Generation takes 5.7\,s per object on the 2,000-item subset on average (median 3.2\,s) on one RTX 6000 Ada GPU, served one request at a time.

\paragraph{Prompts.}
SFT, RL and inference use the same prompts, with the image before the user prompt:

\smallskip\noindent\fcolorbox{black!35}{black!4}{\parbox{\dimexpr\linewidth-2\fboxsep-2\fboxrule\relax}{\footnotesize\raggedright
\textbf{System prompt:} \emph{You convert a single image of an object into GeoFunc Python that builds it. Output only the code.}\\
\textbf{User prompt:} $\langle$image$\rangle$ \emph{Reconstruct this object as GeoFunc Python.}}}

\section{Data and Model Scaling}
\label{sec:suppl_scaling}

\begin{figure}[t]
  \centering
  \includegraphics[width=\linewidth]{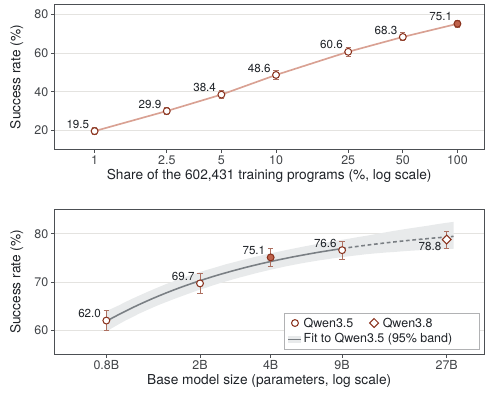}
  \caption{\textbf{Scaling the SFT stage}: success rate on the 2,000-item subset of \bench{} against the share of the training programs for Qwen3.5-4B (top) and against the size of the base model with all training programs (bottom); error bars: 95\% Wilson intervals. Filled marker: the SFT model of \cref{tab:ablation}, the same model in both panels. Bottom: a saturating power law in the number of parameters fitted to the four Qwen3.5 sizes (shaded: 95\% bootstrap band), dashed beyond them; Qwen3.8-27B is a newer generation.}
  \label{fig:suppl_scaling}
\end{figure}

We retrain the SFT stage of \cref{sec:suppl_train} on less training data and on other base models (\cref{fig:suppl_scaling}).
The reference is the SFT model of \cref{tab:ablation}; like it, every model is scored on the 2,000-item subset of \bench{} (\cref{sec:suppl_bench}).
Differences between two models are paired per item and given with 95\% confidence intervals from the normal approximation; as every setting is trained once, they do not cover the variation between training runs.

\paragraph{Training data.}
\Cref{fig:suppl_scaling} (top) extends the data rows of \cref{tab:ablation} to seven nested subsets, from 1\% of the training programs to all of them; each subset keeps the shares of sources, domains, subdomains and program lengths of the whole, and each run trains for three epochs over its subset.
Success grows about linearly in the logarithm of the data, by 8.6 points per doubling on average, and every step is significant on paired items (exact McNemar test, $p<10^{-12}$); the last step, from half of the data to all of it, adds the least (6.8 points, \cref{sec:ablation}).
The validation loss follows a power law in the number $N$ of training programs, $L\propto N^{-0.158}$, with no floor that a fit can resolve: fitted to the runs on 1--50\% of the data, the law predicts the loss of the full run within 0.0003.

\paragraph{Base model.}
\Cref{fig:suppl_scaling} (bottom) trains the same programs in the same order on three other sizes of Qwen3.5~\cite{qwen2026qwen35} and on Qwen3.8-27B~\cite{qwen2026qwen38}, a newer generation with the same tokenizer, which we train on 8 NVIDIA B200 GPUs.
Within Qwen3.5 the gains shrink above 4B: success rises by 7.7 points from 0.8B to 2B and by 5.4 points from 2B to 4B, but by only 1.5 points from 4B to 9B (95\% CI [$-0.2$, 3.1]), while training takes 2.3 times as long (48.8 instead of 21.3 hours on the same 8 A100 GPUs).
Qwen3.8-27B reaches 78.8\%, 3.7 points more than the 4B model (95\% CI [2.0, 5.3]) and close to the 79.3\% that the curve fitted to the Qwen3.5 sizes predicts for its size; its gain lies mostly on items whose program structure does not occur in training (4.6 points, [2.4, 6.7], against 1.3, [$-0.7$, 3.2], on the others).
Weights saved after the second of the three epochs, before the learning rate has fully decayed, solve fewer items than the final ones, 1.8 points fewer for the 4B model ([0.1, 3.4]) and 2.9 for the 9B model ([1.2, 4.6]), although the validation loss of the 9B and 27B models is lowest at that point.

\section{\bench{} and Evaluation Protocol}
\label{sec:suppl_bench}

\begin{table*}[t]
  \centering
  \scriptsize
  \setlength{\tabcolsep}{3.5pt}
  \definecolor{tabunranked}{gray}{0.4}
  \begin{tabular}{@{}l l cccc cccc cccc@{}}
  \toprule
   & & \multicolumn{4}{c}{Overall} & \multicolumn{4}{c}{PART success by Opitz class} & \multicolumn{4}{c}{Object success} \\
  \cmidrule(lr){3-6}\cmidrule(lr){7-10}\cmidrule(l){11-14}
  Method & Input & Exec & Succ. & F@0.02 & IoU-s. & rot. & flat & long & cubic & ARCH & ITEM & EQPT & ORGA \\
  \midrule
  \model{} (ours) & 1 image (ours) & 99.7 & \textbf{80.7} & \textbf{82.4} & \textbf{70.0} & \textbf{84.8} & \textbf{89.2} & \textbf{91.6} & \textbf{80.0} & \textbf{83.5} & \textbf{81.1} & \textbf{78.5} & \textbf{41.9} \\
  \midrule
  \multicolumn{14}{@{}l}{\emph{Proprietary Models (Blender Python)}} \\
  GPT-6 Astra & 1 image (ours) & 98.9 & 47.5 & 57.9 & \underline{51.5} & 58.0 & \underline{70.5} & \underline{84.4} & 29.4 & 39.8 & 47.8 & \underline{45.6} & 16.2 \\
  GPT-5.6 Sol & 1 image (ours) & 99.0 & 23.9 & 42.6 & 40.2 & 32.0 & 29.5 & 50.6 & 12.8 & 18.8 & 26.6 & 26.0 & 5.4 \\
  Claude Opus 5.5 & 1 image (ours) & \textbf{99.8} & 36.0 & 50.9 & 46.4 & 48.4 & 53.0 & 61.0 & 20.8 & 31.0 & 33.6 & 35.8 & 11.7 \\
  Claude Fable 5.1 & 1 image (ours) & 99.0 & 29.3 & 45.3 & 41.7 & 39.2 & 49.7 & 40.3 & 14.4 & 23.0 & 29.6 & 28.1 & 9.0 \\
  Gemini 4 Argon & 1 image (ours) & 88.8 & 44.3 & 52.9 & 47.3 & 53.6 & 61.9 & 62.3 & \underline{34.7} & 46.0 & 36.2 & 42.9 & 16.2 \\
  \midrule
  \multicolumn{14}{@{}l}{\emph{Open-sourced VLMs (Blender Python)}} \\
  Gemma 4 31B & 1 image (ours), thinking on & 84.3 & 13.8 & 29.4 & 27.5 & 19.2 & 24.5 & 24.7 & 6.7 & 10.3 & 12.3 & 13.0 & 2.7 \\
  Gemma 4 31B & 1 image (ours), thinking off & 79.3 & 13.5 & 26.9 & 25.2 & 20.0 & 23.2 & 18.2 & 4.2 & 11.5 & 12.0 & 16.0 & 0.9 \\
  Muse Glimmer 30B & 1 image (ours), reasoning high & 72.5 & 9.0 & 22.5 & 21.3 & 8.8 & 18.9 & 18.2 & 2.2 & 6.5 & 7.3 & 10.9 & 2.7 \\
  Muse Glimmer 30B & 1 image (ours), reasoning low & 61.6 & 5.7 & 16.3 & 15.7 & 8.4 & 11.6 & 16.9 & 1.7 & 1.9 & 3.3 & 6.5 & 0.9 \\
  Qwen3.8-27B & 1 image (ours), thinking on & 92.6 & 12.1 & 29.8 & 28.6 & 15.6 & 18.2 & 18.2 & 6.7 & 6.1 & 14.9 & 13.3 & 3.6 \\
  Qwen3.8-27B & 1 image (ours), thinking off & 62.1 & 6.5 & 17.4 & 16.2 & 6.8 & 15.2 & 15.6 & 1.4 & 2.7 & 6.0 & 7.4 & 0.9 \\
  Qwen3.5-4B & 1 image (ours), thinking on & 1.1 & 0.0 & 0.1 & 0.2 & 0.0 & 0.0 & 0.0 & 0.0 & 0.0 & 0.0 & 0.0 & 0.0 \\
  Qwen3.5-4B & 1 image (ours), thinking off & 0.5 & 0.1 & 0.1 & 0.1 & 0.0 & 0.0 & 1.3 & 0.0 & 0.0 & 0.0 & 0.0 & 0.0 \\
  \midrule
  \multicolumn{14}{@{}l}{\emph{Domain Code Models (CadQuery Python)}} \\
  CAD-Coder & 1 image$^\ast$ & 88.5 & 17.6 & 30.8 & 29.4 & 30.8 & 33.4 & 45.5 & 11.7 & 12.3 & 10.6 & 10.1 & 0.0 \\
  CAD-Coder & 1 image (ours) & 92.8 & 14.5 & 29.1 & 28.3 & 22.4 & 30.1 & 39.0 & 6.9 & 8.8 & 11.3 & 9.2 & 0.0 \\
  cadrille & 1 image (own view) & \underline{99.8} & 3.3 & 15.9 & 15.0 & 15.2 & 3.3 & 6.5 & 0.3 & 1.1 & 1.3 & 1.5 & 0.0 \\
  cadrille & 1 image (ours) & 99.3 & 0.0 & 2.1 & 1.5 & 0.0 & 0.0 & 0.0 & 0.0 & 0.0 & 0.0 & 0.0 & 0.0 \\
  CADEvolve & 1 image (ours) & 98.0 & 0.5 & 9.4 & 10.7 & 1.6 & 0.0 & 0.0 & 0.0 & 0.0 & 0.7 & 1.2 & 0.0 \\
  \textcolor{tabunranked}{cadrille$^\dagger$} & \textcolor{tabunranked}{4 GT views} & \textcolor{tabunranked}{99.8} & \textcolor{tabunranked}{72.8} & \textcolor{tabunranked}{79.0} & \textcolor{tabunranked}{67.5} & \textcolor{tabunranked}{80.0} & \textcolor{tabunranked}{97.0} & \textcolor{tabunranked}{98.7} & \textcolor{tabunranked}{83.9} & \textcolor{tabunranked}{57.9} & \textcolor{tabunranked}{58.8} & \textcolor{tabunranked}{68.9} & \textcolor{tabunranked}{20.7} \\
  \textcolor{tabunranked}{CADEvolve$^\dagger$} & \textcolor{tabunranked}{8 GT views} & \textcolor{tabunranked}{97.3} & \textcolor{tabunranked}{70.5} & \textcolor{tabunranked}{76.3} & \textcolor{tabunranked}{68.6} & \textcolor{tabunranked}{80.8} & \textcolor{tabunranked}{92.4} & \textcolor{tabunranked}{97.4} & \textcolor{tabunranked}{90.3} & \textcolor{tabunranked}{57.1} & \textcolor{tabunranked}{49.2} & \textcolor{tabunranked}{63.0} & \textcolor{tabunranked}{16.2} \\
  \midrule
  \multicolumn{14}{@{}l}{\emph{3D Generators (a mesh, no program)}} \\
  TRELLIS & 1 image (ours) & / & 29.9 & 48.5 & 36.1 & 64.0 & 29.1 & 28.6 & 14.2 & 21.8 & 43.2 & 23.1 & 11.7 \\
  TRELLIS.2 & 1 image (ours) & / & \underline{48.6} & \underline{59.7} & 47.2 & \underline{65.6} & 57.6 & 46.8 & \underline{34.7} & \underline{49.4} & \underline{52.8} & 43.8 & \underline{34.2} \\
  SAM 3D Objects & 1 image (ours) & / & 42.4 & 54.4 & 40.9 & 58.4 & 50.0 & 50.6 & 32.8 & 41.0 & 46.5 & 37.6 & 18.0 \\
  \bottomrule
  \end{tabular}
  \caption{\textbf{Every input setting on \bench{}} (2,000 items; metrics of \cref{tab:results}). Ours: the image \model{} reads; own view: the first of cadrille's four renders. $^\ast$Rendered in CAD-Coder's style. $^\dagger$Reads 4 or 8 rendered images (including depth maps for CADEvolve); not ranked (gray). Bold: best; underline: second best.}
  \label{tab:suppl_settings}
\end{table*}

\begin{table*}[t]
  \centering
  \scriptsize
  \setlength{\tabcolsep}{5pt}
  \definecolor{tabunranked}{gray}{0.4}
  \begin{tabular}{@{}l l ccc ccc c@{}}
  \toprule
   & & \multicolumn{3}{c}{F@$\tau$\,$\uparrow$} & \multicolumn{3}{c}{CD $<\tau$ (\%)\,$\uparrow$} & CD \\
  \cmidrule(lr){3-5}\cmidrule(lr){6-8}
  Method & Input & 0.005 & 0.01 & 0.05 & 0.005 & 0.01 & 0.05 & median\,$\downarrow$ \\
  \midrule
  \model{} (ours) & 1 image & \textbf{53.8} & \textbf{69.7} & \textbf{93.4} & \textbf{37.5} & \textbf{59.5} & \textbf{95.4} & \textbf{0.0073} \\
  \midrule
  \multicolumn{9}{@{}l}{\emph{Proprietary Models (Blender Python)}} \\
  GPT-6 Astra & 1 image & 25.9 & 40.6 & \underline{79.7} & 7.1 & 22.2 & \underline{80.3} & 0.0209 \\
  GPT-5.6 Sol & 1 image & 15.8 & 26.8 & 67.1 & 1.6 & 7.0 & 63.5 & 0.0353 \\
  Claude Opus 5.5 & 1 image & 21.7 & 34.8 & 73.7 & 5.0 & 15.2 & 72.4 & 0.0266 \\
  Claude Fable 5.1 & 1 image & 18.8 & 30.2 & 67.9 & 4.3 & 11.2 & 64.2 & 0.0343 \\
  Gemini 4 Argon & 1 image & 24.4 & 37.7 & 71.7 & 7.9 & 22.1 & 71.5 & \underline{0.0200} \\
  \midrule
  \multicolumn{9}{@{}l}{\emph{Open-sourced VLMs (Blender Python)}} \\
  Gemma 4 31B & 1 image & 11.5 & 19.1 & 47.9 & 1.3 & 5.0 & 40.9 & 0.0520 \\
  Muse Glimmer 30B & 1 image & 8.6 & 14.2 & 38.3 & 0.9 & 3.1 & 30.9 & 0.0599 \\
  Qwen3.8-27B & 1 image & 10.9 & 18.4 & 50.9 & 0.8 & 3.0 & 42.6 & 0.0548 \\
  Qwen3.5-4B & 1 image & 0.0 & 0.1 & 0.3 & 0.0 & 0.0 & 0.1 & 0.1320 \\
  \midrule
  \multicolumn{9}{@{}l}{\emph{Domain Code Models (CadQuery Python)}} \\
  CAD-Coder & 1 image$^\ast$ & 13.8 & 21.2 & 47.9 & 3.9 & 9.2 & 39.5 & 0.0586 \\
  \textcolor{tabunranked}{cadrille$^\dagger$} & \textcolor{tabunranked}{4 GT views} & \textcolor{tabunranked}{55.4} & \textcolor{tabunranked}{68.4} & \textcolor{tabunranked}{89.7} & \textcolor{tabunranked}{31.9} & \textcolor{tabunranked}{51.1} & \textcolor{tabunranked}{92.3} & \textcolor{tabunranked}{0.0097} \\
  \textcolor{tabunranked}{CADEvolve$^\dagger$} & \textcolor{tabunranked}{8 GT views} & \textcolor{tabunranked}{61.2} & \textcolor{tabunranked}{68.7} & \textcolor{tabunranked}{86.3} & \textcolor{tabunranked}{39.6} & \textcolor{tabunranked}{53.9} & \textcolor{tabunranked}{88.6} & \textcolor{tabunranked}{0.0079} \\
  \midrule
  \multicolumn{9}{@{}l}{\emph{3D Generators (a mesh, no program)}} \\
  TRELLIS & 1 image & 21.8 & 35.0 & 64.3 & 5.3 & 16.6 & 51.4 & 0.0462 \\
  TRELLIS.2 & 1 image & \underline{29.9} & \underline{45.8} & 73.5 & \underline{11.2} & \underline{31.3} & 66.0 & 0.0217 \\
  SAM 3D Objects & 1 image & 20.3 & 36.1 & 74.6 & 1.9 & 16.3 & 69.0 & 0.0248 \\
  \bottomrule
  \end{tabular}
  \caption{\textbf{Metric variants on \bench{}} (2,000 items; failures count as 0). F@$\tau$: F-score at $\tau$. CD $<\tau$: items within a Chamfer distance of $\tau$, so CD $<0.02$ is Succ.\ in \cref{tab:results}. CD median: over the items with a mesh. $^\ast$, $^\dagger$: as in \cref{tab:results}. Bold: best; underline: second best.}
  \label{tab:suppl_variants}
\end{table*}

\begin{table*}[t]
  \centering
  \scriptsize
  \setlength{\tabcolsep}{4pt}
  \definecolor{tabunranked}{gray}{0.4}
  \begin{tabular}{@{}l cc ccc ccccc@{}}
  \toprule
   & \multicolumn{2}{c}{As predicted} & \multicolumn{3}{c}{Best of 24 rotations} & \multicolumn{5}{c}{Best of 24 rotations, success by domain} \\
  \cmidrule(lr){2-3}\cmidrule(lr){4-6}\cmidrule(l){7-11}
  Method & Succ. & Turned & Succ. & F@0.02 & IoU-s. & PART & ARCH & ITEM & EQPT & ORGA \\
  \midrule
  \model{} (ours) & 80.7 & 3.9 & \textbf{81.2} & \textbf{83.0} & \textbf{70.4} & \textbf{85.1} & \underline{83.5} & \textbf{81.9} & \textbf{79.9} & \underline{43.2} \\
  \midrule
  TRELLIS & 29.9 & 67.1 & 75.5 & 77.4 & 56.6 & 80.9 & 76.6 & \underline{75.4} & 74.0 & 30.6 \\
  TRELLIS.2 & 48.6 & 47.2 & \underline{78.7} & \underline{79.9} & \underline{62.1} & \underline{81.9} & \textbf{85.8} & 74.1 & \underline{77.8} & \textbf{47.7} \\
  SAM 3D Objects & 42.4 & 43.0 & 68.5 & 70.1 & 51.6 & 73.1 & 73.2 & 64.1 & 66.6 & 34.2 \\
  \bottomrule
  \end{tabular}
  \caption{\textbf{Best of 24 axis-aligned rotations,} an oracle on \bench{} (2,000 items): every prediction, ours included, is scored under the rotation with the lowest Chamfer distance to the ground truth, one of $\pm$X, $\pm$Y, $\pm$Z made vertical and then 0, 90, 180 or 270$^\circ$ about it, chosen per item. As predicted: success as in \cref{tab:results}. Turned: share of items whose best rotation is not the identity. Other columns as in \cref{tab:results} (\%). Bold: best; underline: second best.}
  \label{tab:suppl_rot24}
\end{table*}

\begin{table*}[t]
  \centering
  \scriptsize
  \setlength{\tabcolsep}{3.5pt}

\begin{tabular}{@{}l cccc ccccc rr@{}}
\toprule
 & \multicolumn{4}{c}{Overall} & \multicolumn{5}{c}{Success by domain\,$\uparrow$} & \multicolumn{2}{c}{Per object} \\
\cmidrule(lr){2-5}\cmidrule(lr){6-10}\cmidrule(l){11-12}
Method & Exec\,$\uparrow$ & Succ.\,$\uparrow$ & F@0.02\,$\uparrow$ & IoU-s.\,$\uparrow$ & PART & ARCH & ITEM & EQPT & ORGA & \$\,$\downarrow$ & s\,$\downarrow$ \\
\midrule
\multicolumn{12}{@{}l}{\emph{API models, single pass (Blender Python)}} \\
GPT-6 Astra [Medium] & \textbf{100.0} & 40.0 & 50.8 & 51.3 & \underline{75.0} & \underline{50.0} & 25.0 & 50.0 & 0.0 & 0.138 & 50.0 \\
GPT-6 Astra [Max] & \textbf{100.0} & 55.0 & 62.6 & 60.9 & \textbf{100.0} & \underline{50.0} & 25.0 & \underline{75.0} & \underline{25.0} & 0.907 & 529 \\
Claude Fable 5.1 [Low] & \textbf{100.0} & 30.0 & 41.7 & 43.2 & \underline{75.0} & 25.0 & 25.0 & 25.0 & 0.0 & 0.072 & 11.6 \\
Claude Fable 5.1 [High] & \textbf{100.0} & 35.0 & 47.0 & 42.1 & \underline{75.0} & 25.0 & 25.0 & 25.0 & \underline{25.0} & 0.108 & 20.7 \\
Claude Fable 5.1 [Max] & \underline{95.0} & 50.0 & 58.0 & 56.3 & 50.0 & \underline{50.0} & 25.0 & \underline{75.0} & \textbf{50.0} & 2.25 & 563 \\
Gemini 4 Argon [Low] & \underline{95.0} & 35.0 & 46.2 & 45.6 & \underline{75.0} & 25.0 & 0.0 & 50.0 & \underline{25.0} & 0.053 & 74.0 \\
Gemini 4 Argon [High] & 90.0 & 60.0 & 62.3 & 59.7 & \textbf{100.0} & \underline{50.0} & \underline{50.0} & \underline{75.0} & \underline{25.0} & 0.317 & 334 \\
GPT-5.6 Sol [Medium]$^\dagger$ & \textbf{100.0} & 30.0 & 45.7 & 45.0 & \underline{75.0} & 25.0 & 0.0 & 25.0 & \underline{25.0} & 0.057 & 43.6 \\
Claude Opus 5.5 [Low]$^\dagger$ & \textbf{100.0} & 25.0 & 45.5 & 47.4 & \underline{75.0} & 25.0 & 0.0 & 25.0 & 0.0 & 0.023 & 6.5 \\
Claude Opus 5.5 [High]$^\dagger$ & \textbf{100.0} & 40.0 & 46.3 & 50.7 & \underline{75.0} & 25.0 & 25.0 & \underline{75.0} & 0.0 & 0.046 & 17.6 \\
Claude Opus 5.5 [Max]$^\dagger$ & \textbf{100.0} & 60.0 & 67.3 & 66.4 & \underline{75.0} & \textbf{75.0} & \underline{50.0} & \underline{75.0} & \underline{25.0} & 2.59 & 1{,}210 \\
\midrule
\multicolumn{12}{@{}l}{\emph{API coding agents, render and compare (up to 6 renders)}} \\
GPT-6 Astra & \textbf{100.0} & \underline{75.0} & 73.4 & 69.3 & \textbf{100.0} & \textbf{75.0} & \textbf{75.0} & \textbf{100.0} & \underline{25.0} & 0.524 & 157 \\
GPT-6 Astra Ultra & \textbf{100.0} & \underline{75.0} & \underline{78.5} & \textbf{77.9} & \textbf{100.0} & \textbf{75.0} & \underline{50.0} & \textbf{100.0} & \textbf{50.0} & 4.58 & 648 \\
Claude Fable 5.1 & \textbf{100.0} & 40.0 & 51.4 & 53.5 & 50.0 & 25.0 & 25.0 & \underline{75.0} & \underline{25.0} & 1.76 & 264 \\
Gemini 4 Argon & \underline{95.0} & 60.0 & 67.4 & 65.5 & \textbf{100.0} & \textbf{75.0} & \underline{50.0} & 50.0 & \underline{25.0} & 0.994 & 1{,}315 \\
GPT-5.6 Sol$^\dagger$ & \textbf{100.0} & 30.0 & 49.3 & 53.5 & \underline{75.0} & 25.0 & 0.0 & 25.0 & \underline{25.0} & 0.310 & 237 \\
Claude Opus 5.5$^\dagger$ & \textbf{100.0} & 55.0 & 57.4 & 58.5 & \textbf{100.0} & \underline{50.0} & 25.0 & \underline{75.0} & \underline{25.0} & 0.330 & 118 \\
\midrule
\multicolumn{12}{@{}l}{\emph{3DCodeVerse harness (judge and 2 refinements)}} \\
GPT-6 Astra & \textbf{100.0} & 25.0 & 41.8 & 44.1 & 50.0 & 25.0 & 0.0 & 25.0 & \underline{25.0} & 4.11 & 551 \\
Claude Fable 5.1 & \textbf{100.0} & 15.0 & 37.9 & 38.5 & 25.0 & 25.0 & 0.0 & 25.0 & 0.0 & 11.63 & 1{,}516 \\
Gemini 4 Argon & \textbf{100.0} & 35.0 & 44.7 & 44.8 & 50.0 & \underline{50.0} & 25.0 & 25.0 & \underline{25.0} & 4.07 & 5{,}212 \\
GPT-5.6 Sol$^\dagger$ & 90.0 & 20.0 & 35.4 & 34.0 & 25.0 & 25.0 & 0.0 & 50.0 & 0.0 & 5.79 & 5{,}711 \\
Claude Opus 5.5$^\dagger$ & \textbf{100.0} & 25.0 & 40.4 & 41.2 & 25.0 & 25.0 & 25.0 & 25.0 & \underline{25.0} & 2.93 & 6{,}148 \\
\midrule
\multicolumn{12}{@{}l}{\emph{VIGA (up to 10 rounds)}} \\
VIGA (Qwen3.8-27B) & \textbf{100.0} & 20.0 & 34.0 & 36.8 & 0.0 & \underline{50.0} & 0.0 & 50.0 & 0.0 & 0.735 & 9{,}711 \\
\midrule
\multicolumn{12}{@{}l}{\emph{Ours, one pass (GeoFunc)}} \\
\model{} (ours) & \textbf{100.0} & \textbf{80.0} & \textbf{80.5} & \underline{75.7} & \textbf{100.0} & \textbf{75.0} & \textbf{75.0} & \textbf{100.0} & \textbf{50.0} & \textbf{0.0027} & 8.8 \\
\bottomrule
\end{tabular}
  \caption{\textbf{All runs of \cref{fig:frontier}} on its 20 test items: the metrics of \cref{tab:results}, and the marginal inference cost (\$) and time (s) per object. Brackets give the reasoning effort of a single pass. $^\dagger$Model of the previous generation. Bold: best; underline: second best.}
  \label{tab:suppl_frontier}
\end{table*}

\paragraph{Splits.}
\dataset{} is split into 602,431 training, 5,000 validation and 10,000 test objects (\cref{sec:data}); \bench{} is built from the test objects, and its fixed 2,000-item subset, described below, is the evaluation set of \cref{tab:results,tab:ablation}.
Each source receives a test quota that grows with the square root of its size.
Where a source has an official test split or benchmark, its test objects are drawn from it: 3,707 of the 10,000 objects are such items and 1,138 more come from the validation split of Sand3D.
Every official test item is excluded from training, whether it is drawn or not.
Within a source, objects are drawn by a systematic sample over subdomain, category and program length.
A training object is removed when its mesh nearly duplicates a test object or an excluded item, and every test program must reproduce its ground-truth mesh under the benchmark's scorer, so a success rate of 100\% is attainable.

\paragraph{The 2,000-item subset.}
All methods are compared on a fixed subset that keeps the source shares of the test set: 989 PART (250 rotational, 302 flat, 77 long and 360 cubic parts), 261 ARCH, 301 ITEM, 338 EQPT and 111 ORGA objects, drawn from every source of \cref{tab:suppl_sources}.

\paragraph{Protocol.}
\model{} reads one $518\times518$ render of the ground-truth mesh, in the convention of its training images.
Proprietary models answer once from the same image, each through its vendor's command-line interface in a single turn without tool use, to a prompt that asks for one Blender~5.0 Python script and states the frame and camera conventions; Claude and Gemini run at low reasoning effort, GPT at the Codex default (medium).
Open-sourced VLMs read the same image with the prompts of \cref{sec:suppl_train}, ``GeoFunc Python'' replaced by ``Blender~5.0 Python'', and write at most 12,288 new tokens, the thinking included; their programs, like those of the proprietary models, run in Blender~5.0.1.
Domain code models run their released inference code and execute in a sandbox; 3D generators draw one sample from the same image as \model{}.
Each mesh is centered and scaled to a unit longest edge and is compared with the ground truth without alignment.
On the surface of the predicted mesh we draw 8,192 query points $Q$ and 262,144 target points $T$ uniformly, and $Q^\star$ and $T^\star$ likewise on the ground truth; with $\delta(x,T)=\min_{y\in T}\lVert x-y\rVert_2$, the Chamfer distance is
\begin{equation}
  d=\frac{1}{2}\Bigl(\frac{1}{|Q|}\sum_{x\in Q}\delta(x,T^\star)+\frac{1}{|Q^\star|}\sum_{x\in Q^\star}\delta(x,T)\Bigr),
  \label{eq:suppl_cd}
\end{equation}
and an item succeeds if $d<0.02$.
F@0.02 is the harmonic mean of the shares of $Q$ and of $Q^\star$ within 0.02 of the other mesh's target points, and the volumetric IoU uses a $64^3$ grid.
Differences are paired per item and given with 95\% confidence intervals from 2,000 bootstrap resamples of the items; the items a baseline was trained on, 95 for CADEvolve, are left out of its comparison.

\paragraph{Input settings.}
\cref{tab:suppl_settings} lists every setting we ran for each baseline; \cref{tab:results} keeps the best input of each domain code model and, for the open-sourced VLMs, thinking on (Muse Glimmer: high reasoning), the better setting for all of them but Qwen3.5-4B, which fails either way.
cadrille and CADEvolve fail almost every item from one image, so the main table gives them their native multi-view input; six of CADEvolve's eight views are depth maps.
CAD-Coder's training renderer is not released; we emulate its renders, which on CAD-Coder's own test designs costs it a few points against the real renders, so its row may slightly underestimate it.

\paragraph{Metric variants.}
\cref{tab:suppl_variants} scores the same predictions at other thresholds, and \model{} leads every single-image method at each of them.
Only at the finest threshold, 0.005, do the multi-view baselines, which see renders of the ground truth, reach a higher F-score (61.2 and 55.4 against 53.8), and CADEvolve also a higher share of items below it (39.6\% against 37.5\%).

\section{Additional Results on \bench{}}
\label{sec:suppl_results}

\paragraph{Orientation.}
\cref{tab:suppl_rot24} scores every prediction under the best of 24 axis-aligned rotations, chosen per item with the ground truth.
This oracle mostly helps the 3D generators, whose meshes come in their own frame: their best rotation differs from the identity on 43--67\% of the items, against 4\% for \model{}.
Under the oracle, TRELLIS.2 leads on architecture and furniture and on organic shapes, and \model{} on the other three domains.

\paragraph{Accuracy versus cost.}
\cref{tab:suppl_frontier} lists all runs of \cref{fig:frontier} on its 20 test items, four per domain, which are disjoint from the 2,000-item subset.
Single passes are one turn without tools, at the reasoning effort in brackets.
Coding agents are the same models inside their vendors' agentic coding tools with a render tool: they may build and render their script from the input camera and revise it, and are asked to use at most six renders; GPT-6 Astra Ultra is the sub-agent mode of its tool and used up to ten.
The 3DCodeVerse harness~\cite{gao20263dcodeverse} is hosted by the same tools, and VIGA~\cite{yin2026viga} runs with Qwen3.8-27B for up to ten rounds.
Cost is the marginal inference cost per object: API list prices of November 2026 for the tokens of a run, and \$1.09 per GPU-hour for self-hosted models, with \model{} served one request at a time.
Time is the wall clock of the request or run and excludes the execution of a single-pass program.

\begin{table}[t]
  \centering
  \small
  \setlength{\tabcolsep}{4pt}
  \begin{tabular}{@{}l r ccc@{}}
  \toprule
  Items & $n$ & SFT & SFT + RL & $\Delta$ \\
  \midrule
  \multicolumn{5}{@{}l}{\emph{Program structure}} \\
  Structure seen in training & 557 & 90.5 & 91.0 & $+0.5$ \\
  Structure not in training & 1{,}443 & 69.2 & 76.7 & $+7.6$ \\
  \midrule
  \multicolumn{5}{@{}l}{\emph{Length of the ground-truth program}} \\
  $\le$ 128 tokens & 216 & 93.1 & 96.3 & $+3.2$ \\
  129--256 & 290 & 86.2 & 88.6 & $+2.4$ \\
  257--512 & 505 & 80.4 & 85.5 & $+5.0$ \\
  513--1{,}024 & 491 & 71.1 & 78.9 & $+7.8$ \\
  1{,}025--2{,}048 & 354 & 61.6 & 67.7 & $+6.1$ \\
  $>$ 2{,}048 & 144 & 54.2 & 62.9 & $+8.7$ \\
  \midrule
  \multicolumn{5}{@{}l}{\emph{Population}} \\
  Official test item of its source & 967 & 75.7 & 81.6 & $+5.9$ \\
  Sampled & 1{,}033 & 74.5 & 79.9 & $+5.3$ \\
  \midrule
  All & 2{,}000 & 75.1 & 80.7 & $+5.6$ \\
  \bottomrule
  \end{tabular}
  \caption{\textbf{Success rate by slice} on the 2,000-item subset of \bench{} (\%; SFT as in \cref{tab:ablation}, SFT + RL as in \cref{tab:results}). Structure: whether the item's program, with its numbers masked, occurs among the training programs. $\Delta$: from the unrounded rates.}
  \label{tab:suppl_slices}
\end{table}

\begin{figure*}[tp]
  \centering
  \includegraphics[width=\linewidth]{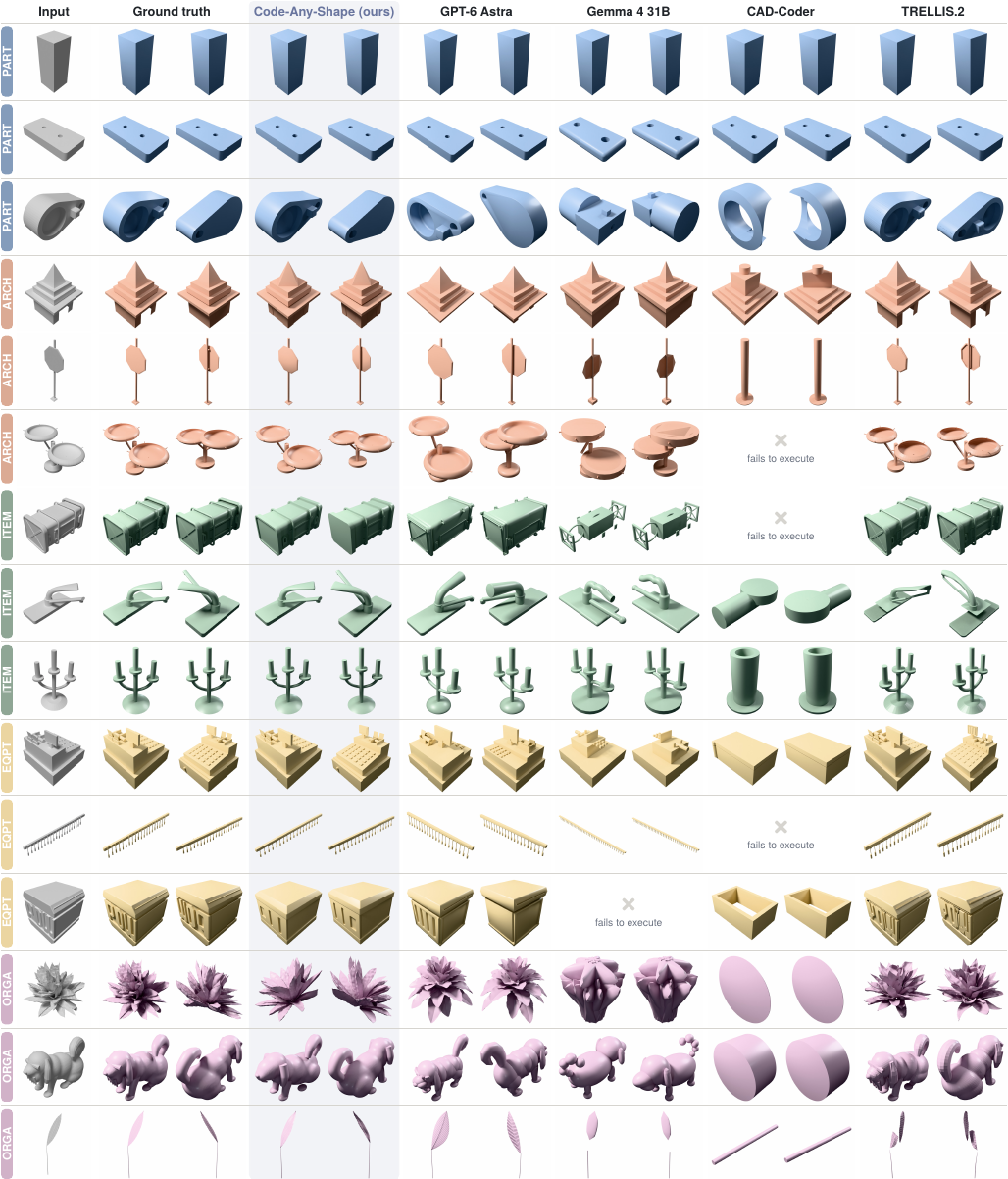}
  \caption{\textbf{More comparisons}: three more test items per domain, in the layout of \cref{fig:qualitative}. \model{} recovers 13 of the 15 shapes (Chamfer distance $<0.02$), against four for GPT-6 Astra, two each for Gemma 4 31B and CAD-Coder, and six for TRELLIS.2.}
  \label{fig:suppl_qual}
\end{figure*}

\paragraph{Slices.}
\cref{tab:suppl_slices} splits the success rate by program structure, by the length of the ground-truth program and by population.
Of the 2,000 items, 1,443 have a program structure that never occurs in training; RL helps most on these items and on long programs.
RL also shortens the generated programs, from 844 to 532 tokens on average, against 785 for the ground-truth programs.

\begin{table}[t]
  \centering
  \small
  \setlength{\tabcolsep}{4pt}
  \begin{tabular}{@{}l ccccc ccc@{}}
  \toprule
   & \multicolumn{5}{c}{Best of $k$ samples (\%)} & \multicolumn{3}{c}{Items solved by} \\
  \cmidrule(lr){2-6}\cmidrule(l){7-9}
  Model & 1 & 2 & 4 & 8 & 16 & all & some & none \\
  \midrule
  SFT & 70.9 & 81.0 & 85.8 & 88.3 & 90.7 & 723 & 1{,}091 & 186 \\
  SFT + RL & 79.3 & 84.0 & 87.5 & 89.5 & 91.5 & 1{,}196 & 633 & 171 \\
  \bottomrule
  \end{tabular}
  \caption{\textbf{Oracle best of $k$ samples} on the 2,000-item subset of \bench{}: the share of items for which at least one of the first $k$ of 16 samples per item (temperature 0.7) succeeds, as in the best-of-8 rows of \cref{tab:ablation}, and the number of items solved by all, some or none of the 16 samples.}
  \label{tab:suppl_bon}
\end{table}

\paragraph{Test-time sampling.}
\cref{tab:suppl_bon} reports the oracle best of the first $k$ of 16 samples per item at temperature 0.7, so that $k=8$ gives the best-of-8 rows of \cref{tab:ablation}.
RL raises the success of a single sample from 70.9\% to 79.3\% but that of the best of 16 only from 90.7\% to 91.5\%: it mostly turns items that some of the samples solve into items that all 16 solve (723 to 1,196).

\section{More Qualitative Results}
\label{sec:suppl_qual}

\Cref{fig:suppl_qual} shows three more test items per domain, selected from the items of the 2,000-item subset under permissive licenses.

\section{External Benchmarks}
\label{sec:suppl_external}

For every benchmark, \model{} reads one $518\times518$ gray render of the ground-truth shape, made with our renderer in the convention of our training images, and never sees the mesh; its programs are scored with the benchmark's own metric code.
Prior entries are taken from each benchmark's public leaderboard or paper and read the benchmark's own input.

\begin{table*}[t]
  \centering
  \small
  \setlength{\tabcolsep}{5pt}
  \definecolor{tabunranked}{gray}{0.4}
  \begin{tabular}{@{}l c c c >{\color{tabunranked}}c >{\color{tabunranked}}c >{\color{tabunranked}}c@{}}
  \toprule
  Method & Exec\,$\uparrow$ & Chamfer\,$\downarrow$ & Uni3D\,$\uparrow$ & Uni3D-img\,$\uparrow$ & SigLIP-2\,$\uparrow$ & DINOv3\,$\uparrow$ \\
  \midrule
  Fable 5 & 0.929 & \underline{0.052} & 0.626 & 0.322 & 0.789 & 0.586 \\
  GPT-5.5 & \underline{0.939} & 0.053 & 0.596 & 0.305 & 0.841 & 0.601 \\
  Claude Opus 4.8 & 0.788 & 0.053 & 0.572 & 0.316 & 0.790 & 0.554 \\
  GPT-5.4 & 0.868 & 0.057 & 0.581 & 0.306 & 0.818 & 0.579 \\
  Gemini 3.5 Flash & 0.547 & 0.057 & \underline{0.627} & 0.311 & 0.813 & 0.580 \\
  Claude Sonnet 4.6 & 0.840 & 0.064 & 0.545 & 0.297 & 0.806 & 0.556 \\
  Gemini 3.1 Pro & 0.703 & 0.065 & 0.587 & 0.293 & 0.818 & 0.583 \\
  Claude Opus 4.7 & 0.934 & 0.066 & 0.516 & 0.286 & 0.809 & 0.555 \\
  GPT-5.4 Mini & 0.792 & 0.070 & 0.519 & 0.295 & 0.798 & 0.538 \\
  Gemini 3.1 Flash Lite & 0.552 & 0.071 & 0.476 & 0.268 & 0.776 & 0.509 \\
  Gemma 4 31B & 0.605 & 0.073 & 0.520 & 0.280 & 0.798 & 0.527 \\
  Gemma 4 26B & 0.574 & 0.076 & 0.434 & 0.262 & 0.780 & 0.481 \\
  Gemini 3 Flash & 0.486 & 0.085 & 0.564 & 0.296 & 0.809 & 0.552 \\
  Claude Haiku 4.5 & 0.524 & 0.088 & 0.342 & 0.225 & 0.747 & 0.399 \\
  \midrule
  \model{} (ours) & \textbf{0.967} & \textbf{0.014} & \textbf{0.839} & 0.292 & 0.792 & 0.558 \\
  \quad seen categories (205) & 0.966 & 0.014 & 0.843 &  &  &  \\
  \quad unseen categories (7) & 1.000 & 0.018 & 0.741 &  &  &  \\
  \midrule
  \textit{Reference mesh as prediction} & / & 0.001 & 0.988 & 0.305 & 0.807 & 0.585 \\
  \bottomrule
  \end{tabular}
  \caption{\textbf{3DCodeBench, image to 3D} (single shot, 212 categories; every metric except Exec averages the items with a mesh, as on the leaderboard). Leaderboard models read four textured views; \model{} reads one gray render. Seen (unseen) categories: our training data holds other (no) instances of the category; not ranked. The last row scores the reference mesh itself. Gray: metrics that also score color and texture against the textured references, not directly comparable and not ranked. Bold: best; underline: second best among the leaderboard models and ours.}
  \label{tab:suppl_tdcb}
\end{table*}

\begin{table*}[t]
  \centering
  \footnotesize
  \setlength{\tabcolsep}{4pt}
  \begin{tabular}{@{}l cccc cccccc cc@{}}
  \toprule
   & \multicolumn{4}{c}{Overall} & \multicolumn{6}{c}{IoU by family} & \multicolumn{2}{c}{Without overlap} \\
  \cmidrule(lr){2-5}\cmidrule(lr){6-11}\cmidrule(l){12-13}
  Method & IoU\,$\uparrow$ & SIoU\,$\uparrow$ & CD\,$\downarrow$ & VSR\,$\uparrow$ & Base & Fusion & Extrude & All-Ops & Mech. & Organic & IoU\,$\uparrow$ & Fusion \\
  \midrule
  Claude Opus 4.7 & \underline{0.412} & 0.108 & 0.101 & 0.798 & 0.545 & 0.444 & \underline{0.391} & \underline{0.365} & \underline{0.505} & \underline{0.221} & \underline{0.410} & 0.436 \\
  Gemini 3.1 Pro & 0.382 & 0.106 & \underline{0.087} & 0.729 & \underline{0.590} & \underline{0.454} & 0.382 & 0.270 & 0.493 & 0.104 & 0.380 & \underline{0.440} \\
  CAD-Coder & 0.354 & \underline{0.115} & 0.157 & 0.946 & 0.498 & 0.388 & 0.338 & 0.281 & 0.433 & 0.187 & 0.353 & 0.380 \\
  Kimi K2.6 & 0.224 & 0.042 & 0.111 & 0.616 & 0.459 & 0.261 & 0.213 & 0.151 & 0.260 & 0.000 & 0.221 & 0.242 \\
  GPT-5.4 & 0.158 & 0.029 & 0.109 & 0.513 & 0.466 & 0.243 & 0.163 & 0.075 & 0.000 & 0.000 & 0.157 & 0.237 \\
  CADEvolve$^\dagger$ & 0.097 & 0.038 & 0.366 & \underline{0.960} & 0.108 & 0.101 & 0.078 & 0.100 & 0.104 & 0.092 & 0.097 & 0.099 \\
  cadrille$^\dagger$ & 0.039 & 0.035 & 0.380 & 0.788 & 0.033 & 0.045 & 0.031 & 0.043 & 0.056 & 0.025 & 0.038 & 0.043 \\
  Qwen3.5-27B & 0.015 & 0.002 & 0.176 & 0.335 & 0.075 & 0.009 & 0.006 & 0.000 & 0.000 & 0.000 & 0.015 & 0.006 \\
  Qwen3.5-9B & 0.000 & 0.000 & 0.195 & 0.099 & 0.000 & 0.000 & 0.000 & 0.000 & 0.000 & 0.000 & 0.000 & 0.000 \\
  \midrule
  \model{} (ours) & \textbf{0.752} & \textbf{0.555} & \textbf{0.051} & \textbf{0.985} & \textbf{0.912} & \textbf{0.789} & \textbf{0.786} & \textbf{0.696} & \textbf{0.843} & \textbf{0.489} & \textbf{0.751} & \textbf{0.779} \\
  \bottomrule
  \end{tabular}
  \caption{\textbf{CADBench, image-to-CAD track} (18,000 items; official aggregation). Leaderboard models read CADBench's single-view render; \model{} reads one gray render. $^\dagger$Mesh-to-CAD models given the single-view image (CADBench appendix). Without overlap: IoU and Fusion IoU without the 951 CAD-Fusion items that share a design with our training data (2,049 left), re-aggregated with the official rules for every method. Bold: best; underline: second best.}
  \label{tab:suppl_cadb}
\end{table*}

\begin{table}[t]
  \centering
  \scriptsize
  \setlength{\tabcolsep}{3pt}
  \begin{tabular}{@{}l ccc@{}}
  \toprule
  Method & Exec (\%)\,$\uparrow$ & IoU (exec.)\,$\uparrow$ & IoU-score\,$\uparrow$ \\
  \midrule
  \multicolumn{4}{@{}l}{\emph{Leaderboard, re-graded by BenchCAD}} \\
  Kimi K3 (max thinking) & -- & -- & 0.367 \\
  Grok 4.6 (xhigh thinking) & -- & -- & 0.364 \\
  Grok 4.6 (high thinking) & -- & -- & 0.351 \\
  Grok 4.5 (high thinking) & -- & -- & 0.319 \\
  Gemini 3.1 Pro (thinking) & 81.5 & 0.355 & 0.289 \\
  Gemini 3.1 Pro & 88.5 & 0.314 & 0.278 \\
  Claude Opus 4.7 (max thinking) & \underline{96.5} & 0.279 & 0.269 \\
  Claude Opus 4.7 & 95.5 & 0.274 & 0.262 \\
  Claude Sonnet 4.6 (max thinking) & 86.5 & 0.257 & 0.222 \\
  Claude Sonnet 4.6 & 79.5 & 0.241 & 0.192 \\
  GPT-5.3 & 81.5 & 0.230 & 0.187 \\
  GPT-4o & 91.0 & 0.200 & 0.182 \\
  GPT-5.3 (max thinking) & 82.0 & 0.219 & 0.179 \\
  OpenAI o3 & 54.0 & 0.226 & 0.122 \\
  Moonshot v1-128k & 12.5 & 0.128 & 0.016 \\
  Moonshot v1-8k & 10.0 & 0.127 & 0.013 \\
  Qwen3-VL-2B & 14.6 & 0.003 & 0.001 \\
  \midrule
  \multicolumn{4}{@{}l}{\emph{Domain models (BenchCAD paper)}} \\
  CADEvolve v3$^\ddagger$ & 92.7 & \underline{0.750} & \underline{0.695} \\
  cadrille (RL)$^\ddagger$ & 91.2 & 0.068 & 0.062 \\
  \midrule
  \model{} (ours) & \textbf{99.2} & \textbf{0.764} & \textbf{0.758} \\
  \midrule
  \multicolumn{4}{@{}l}{\emph{Not ranked: self-reported by vendors (own subsets and inputs)}} \\
  Claude Sonnet 5.5 (max thinking) & -- & -- & 0.747 \\
  Claude Opus 5.5 (max thinking) & -- & -- & 0.730 \\
  Kimi K3.1 Pro (max thinking) & -- & -- & 0.728 \\
  GPT-5.6 Sol (max thinking) & -- & -- & 0.706 \\
  Claude Haiku 5.5 (max thinking) & -- & -- & 0.670 \\
  GPT-5.6 Luna (max thinking) & -- & -- & 0.631 \\
  GPT-5.6 Terra (max thinking) & -- & -- & 0.623 \\
  Claude Fable 5.1 (max thinking) & -- & -- & 0.606 \\
  Claude Opus 5 (max thinking) & -- & -- & 0.497 \\
  GPT-5.5 (max thinking) & -- & -- & 0.444 \\
  Claude Mythos 5 (max thinking) & -- & -- & 0.384 \\
  Claude Mythos Preview (max thinking) & -- & -- & 0.355 \\
  Claude Sonnet 5 (max thinking) & -- & -- & 0.322 \\
  Claude Opus 4.8 (max thinking) & -- & -- & 0.273 \\
  Claude Sonnet 4.6 (max thinking) & -- & -- & 0.267 \\
  Claude Haiku 4.5 (thinking) & -- & -- & 0.155 \\
  \midrule
  \multicolumn{4}{@{}l}{\emph{Not ranked: trained on BenchCAD}} \\
  Qwen3-2B SFT, OOD split & 94.2 & 0.563 & 0.530 \\
  Qwen3-2B SFT, IID split & 88.1 & 0.640 & 0.564 \\
  Qwen3-2B RL, OOD split & 99.1 & 0.714 & 0.708 \\
  Qwen3-2B RL, IID split & 98.9 & 0.752 & 0.744 \\
  \midrule
  \multicolumn{4}{@{}l}{\emph{Not ranked: control}} \\
  GPT-4o (blank image) & 87.0 & 0.080 & 0.070 \\
  \bottomrule
  \end{tabular}
  \caption{\textbf{BenchCAD 1.0, Vision2Code.} Leaderboard entries were re-graded by BenchCAD (single shot, four-view composite input); \model{} is scored on 17,742 records. IoU (exec.) averages executed records; IoU-score counts failures as 0. $^\ddagger$From the BenchCAD paper, IoU-score derived as IoU $\times$ Exec. Self-reported vendor scores, models trained on BenchCAD and a blank-image control are listed but not ranked. Bold: best; underline: second best among ranked entries.}
  \label{tab:suppl_bcad}
\end{table}

\paragraph{3DCodeBench}~\cite{gao20263dcodebench}
(\cref{tab:suppl_tdcb}) asks for a Blender program from images of one reference object per category, 212 categories, in a single shot; two categories whose reference has no usable mesh count as failures.
Leaderboard models read four textured renders; their scores come from the leaderboard website or, where its image-input row repeats the text-input row, from the authors' published rebuttal.
Every metric except Exec averages the items that produced a mesh, as on the leaderboard.
Chamfer distance (squared, on the unit sphere, minimum over four yaw rotations) is the main metric and Uni3D, a point-cloud similarity, the second.
Uni3D-img, SigLIP-2 and DINOv3 compare with the leaderboard's textured reference images, so they also score color and texture, which \model{} never sees in its gray input; they cannot be compared directly with the leaderboard models, and even the untextured reference mesh, scored as a prediction, stays below the best of them on all three.
\cref{tab:suppl_tdcb} prints these three metrics in gray and does not rank them.
205 categories have other instances in our training data (seen) and 7 have none (unseen); the benchmark's own instances are not in our training data.

\paragraph{CADBench}~\cite{doris2026cadbench}
(\cref{tab:suppl_cadb}) has 18,000 items in six families; we take part in its image-to-CAD track, whose models read the benchmark's single-view render.
We run the official evaluation and aggregation: IoU and surface IoU (SIoU) of alpha-wrapped meshes after centroid, gyration-radius and principal-axis alignment, as the median of each family-by-complexity cell with failures as 0, averaged over the cells with the two mesh families weighted three times; CD is the aligned Chamfer distance over valid outputs and VSR the rate of valid shapes.
951 of the 3,000 CAD-Fusion items share a Fusion~360 design with our training data; the last two columns of \cref{tab:suppl_cadb} remove them and re-aggregate every method on the other items from its per-item results.

\paragraph{BenchCAD}~\cite{zhang2026benchcad}
(\cref{tab:suppl_bcad}) asks for the program of a mechanical part from synthetic parametric families that do not overlap our data.
We build each record's ground-truth solid from its CadQuery program; of the 17,900 records, 2 have a solid that does not build and 156 one that fails the official tessellation, so we score the other 17,742, and counting the 156 that fail the tessellation as failures gives an IoU-score of 0.752.
The metric is the official voxel IoU at pitch 1/64 without rotation alignment, and the IoU-score averages it over all records with failures as 0.
Leaderboard models read a $2\times2$ composite of four orthographic views and were re-graded by the benchmark on an undocumented sample of about 200 records (Grok 4.5: 50 records).

\section{Additional Ablations}
\label{sec:suppl_ablations}

Three further ablations retrain the SFT stage of \cref{sec:suppl_train} without the CAD training data or with Blender Python instead of \lang{} as the output language, or its RL stage with parts of the reward (\cref{tab:suppl_cad,tab:suppl_language,tab:suppl_reward}); models are scored and compared as in \cref{sec:suppl_scaling}.

\begin{table}[t]
  \centering
  \small
  \setlength{\tabcolsep}{3.5pt}
  \begin{tabular*}{\linewidth}{@{\extracolsep{\fill}}l r cc c c@{}}
  \toprule
   & & \multicolumn{2}{c}{Training data} & & \\
  \cmidrule(lr){3-4}
  Items & $n$ & No CAD & Mixed & $\Delta$ & 95\% CI \\
  \midrule
  ARCH & 261 & 75.5 & 76.2 & $+0.7$ & [$-3.7$, 5.3] \\
  ITEM & 301 & 72.4 & 75.7 & $+3.3$ & [$-1.4$, 8.0] \\
  EQPT & 338 & 67.8 & 71.3 & $+3.5$ & [$-1.1$, 8.2] \\
  ORGA & 111 & 36.0 & 42.3 & $+6.3$ & [$-1.3$, 13.9] \\
  Non-CAD & 1{,}011 & 67.7 & 70.7 & $+3.0$ & [0.5, 5.6] \\
  \midrule
  PART & 989 & 54.2 & 79.6 & $+25.4$ & [22.0, 28.8] \\
  All & 2{,}000 & 61.0 & 75.1 & $+14.1$ & [11.9, 16.3] \\
  \bottomrule
  \end{tabular*}
  \caption{\textbf{Transfer from CAD data}: success rate (\%) on the 2,000-item subset of \bench{} after SFT on the 238,899 programs of the four non-CAD domains (No CAD) and on all programs, the 363,532 PART programs included (Mixed, the SFT model of \cref{tab:ablation}). Non-CAD: the four non-CAD domains together. $\Delta$: Mixed minus No CAD; 95\% CI of the paired per-item difference (normal approximation).}
  \label{tab:suppl_cad}
\end{table}

\begin{table}[t]
  \centering
  \small
  \setlength{\tabcolsep}{4pt}
  \begin{tabular*}{\linewidth}{@{\extracolsep{\fill}}l ccccc@{}}
  \toprule
  Language & Exec\,$\uparrow$ & Succ.\,$\uparrow$ & F@0.02\,$\uparrow$ & IoU-s.\,$\uparrow$ & Tokens \\
  \midrule
  Blender Python & 92.6 & 69.1 & 72.3 & 62.2 & 2{,}502 \\
  \lang{} & 96.8 & 75.1 & 78.4 & 66.5 & 844 \\
  \bottomrule
  \end{tabular*}
  \caption{\textbf{Output language}: the SFT recipe trained to write plain Blender Python (on the training programs whose translation builds the same shape) or \lang{} (the SFT model of \cref{tab:ablation}), on the 2,000-item subset of \bench{} (\%; metrics of \cref{tab:results}). Tokens: mean length of an answer.}
  \label{tab:suppl_language}
\end{table}

\begin{table}[t]
  \centering
  \small
  \setlength{\tabcolsep}{3pt}
  \begin{tabular*}{\linewidth}{@{\extracolsep{\fill}}ccc cccc@{}}
  \toprule
  \multicolumn{3}{c}{RL reward} & \multicolumn{3}{c}{\bench{} (\%)} & \\
  \cmidrule(r){1-3}\cmidrule(lr){4-6}
  Tiers & Chamfer & Length & Exec\,$\uparrow$ & Succ.\,$\uparrow$ & F@0.02\,$\uparrow$ & Tokens \\
  \midrule
   &  &  & 96.8 & 75.1 & 78.4 & 844 \\
  \midrule
  \yes &  &  & 98.9 & 71.1 & 75.4 & 555 \\
  \yes & \yes &  & 99.1 & 80.6 & 82.1 & 602 \\
  \yes & \yes & \yes & \textbf{99.7} & \textbf{80.7} & \textbf{82.4} & 532 \\
  \bottomrule
  \end{tabular*}
  \caption{\textbf{RL reward}: the RL stage run from the SFT model (first row) with the validity and execution tiers of \cref{eq:reward} alone, with the Chamfer term of \cref{eq:geometry} added, and with the length penalty of \cref{eq:length} as well (last row: \model{}, as in \cref{tab:results}), on the 2,000-item subset of \bench{} (metrics of \cref{tab:results}). Tokens: mean length of an answer.}
  \label{tab:suppl_reward}
\end{table}

\paragraph{Transfer from CAD data.}
All five domains are written in the same canonical \lang{} representation, so what the model learns from one domain can carry over to the others.
To measure this transfer, we train once more on the 238,899 programs of the four non-CAD domains alone, without the 363,532 PART programs (\cref{tab:suppl_cad}).
Mixed training raises success on the non-CAD domains by 3.0 points (95\% CI [0.5, 5.6]), from 67.7\% to 70.7\%, with a gain in each of the four domains, although none is significant on its own items.
The gain lies on items whose program structure occurs in no training program (3.6 points, [0.5, 6.7], against 1.0, [$-2.3$, 4.3], on the others), and no non-CAD test item has a structure that occurs only among the PART programs: the CAD programs supply no structures to copy and appear to improve program writing in general.
The transfer also runs the other way: without a single PART program in training, the model still solves 54.2\% of the PART items (79.6\% with them).
As the mixed run also takes 2.5 times as many optimizer steps, the gain is that of adding the CAD data, not of CAD content against the same amount of other data.

\paragraph{Output language.}
To compare \lang{} with plain Blender Python as the output language, we translate every training program into Blender Python (\texttt{bpy}, \texttt{bmesh} and modifiers, with the few helper algorithms a program needs written out), keep each translation that builds the same shape and fits the training window, and train the same recipe on these Blender Python programs (\cref{tab:suppl_language}).
This model succeeds on 69.1\% of the items, 6.0 points below the \lang{} model (95\% CI [4.2, 7.9]), and trails it on every metric; on mechanical parts, whose profiles, extrusions, Boolean operations, fillets and holes are single \lang{} calls but many lines of \texttt{bmesh} code, the gap is 8.0 points (79.6\% against 71.6\%, [5.4, 10.6]).
The Blender Python programs have 3.3 times as many tokens as the \lang{} programs of the same objects on average, so a training step takes 1.9 times as long and the answers are 3.0 times as long; 7.4\% of these answers stop with an error or are no valid program, against 3.2\% in \lang{}, while the answers that run succeed about as often (74.6\% and 77.6\%).
The translations are written by our translator, so a terser Blender Python style remains untested.

\begin{table}[t]
  \centering
  \small
  \setlength{\tabcolsep}{4pt}
  \begin{tabular*}{\linewidth}{@{\extracolsep{\fill}}l cc cc@{}}
  \toprule
   & \multicolumn{2}{c}{Gray renders} & \multicolumn{2}{c}{Color images} \\
  \cmidrule(lr){2-3}\cmidrule(l){4-5}
  Training & Exec\,$\uparrow$ & Succ.\,$\uparrow$ & Exec\,$\uparrow$ & Succ.\,$\uparrow$ \\
  \midrule
  SFT & 96.8 & 75.1 & 78.4 & 33.0 \\
  + RL & \textbf{99.7} & \textbf{80.7} & 98.0 & 54.6 \\
  \midrule
  + Color SFT & 96.8 & 71.9 & 97.2 & 70.5 \\
  + Hybrid RL & \textbf{99.7} & 80.1 & \textbf{99.6} & \textbf{76.7} \\
  \bottomrule
  \end{tabular*}
  \caption{\textbf{Transfer to color images}: the 2,000-item subset of \bench{} with gray renders or color images of the same items as input (\%; metrics of \cref{tab:results}). + RL: \model{}. + Color SFT: one epoch on color images of 60K training objects. + Hybrid RL: RL on half color, half gray images. Bold: best.}
  \label{tab:suppl_color}
\end{table}

\begin{figure}[t]
  \centering
  \includegraphics[width=\linewidth]{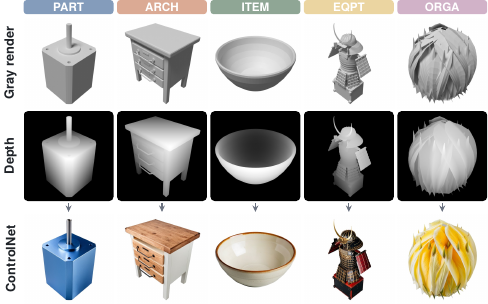}
  \caption{\textbf{Color images} of one test item per domain. Top: the gray render that \model{} reads. Middle: the depth of the ground-truth mesh from the same viewpoint, the condition of the ControlNet. Bottom: the image that RealVisXL V5.0 generates through the ControlNet from this depth and a text prompt, cut out with the object's silhouette.}
  \label{fig:suppl_color}
\end{figure}

\begin{figure*}[tp]
  \centering
  \includegraphics[width=\linewidth]{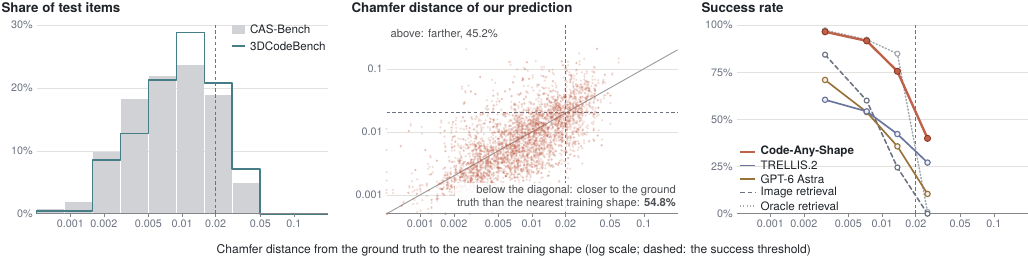}\\[7pt]

{\footnotesize
\definecolor{tabunranked}{gray}{0.4}
\setlength{\tabcolsep}{4.2pt}
\begin{tabular}{@{}l c c c c c @{\hspace{14pt}} c c c c c@{}}
\toprule
& \multicolumn{5}{c}{Success rate (\%)} & \multicolumn{5}{c}{Closer than the nearest training shape (\%)} \\
\cmidrule(lr){2-6} \cmidrule(l){7-11}
Distance $d$ & $<$0.005 & 0.005--0.01 & 0.01--0.02 & $\ge$0.02 & All & $<$0.005 & 0.005--0.01 & 0.01--0.02 & $\ge$0.02 & All \\
\midrule
Items & 612 & 539 & 543 & 306 & 2{,}000 & 612 & 539 & 543 & 306 & 2{,}000 \\
\midrule
Image retrieval & 84.2 & 59.9 & 24.5 & 0.0 & 48.5 & -- & -- & -- & -- & -- \\
Oracle retrieval$^\ast$ & 97.1 & 92.2 & 84.7 & 1.0 & 77.7 & -- & -- & -- & -- & -- \\
\midrule
GPT-6 Astra & 70.8 & 53.8 & 35.7 & 10.5 & 47.5 & 8.0 & 9.3 & 15.8 & 23.2 & 12.8 \\
TRELLIS.2 & 60.3 & 54.2 & 42.2 & 27.1 & 48.6 & 10.3 & 21.7 & 28.4 & 32.7 & 21.7 \\
\textcolor{tabunranked}{CADEvolve$^\dagger$} & \textcolor{tabunranked}{87.7} & \textcolor{tabunranked}{73.8} & \textcolor{tabunranked}{61.3} & \textcolor{tabunranked}{46.1} & \textcolor{tabunranked}{70.5} & \textcolor{tabunranked}{47.1} & \textcolor{tabunranked}{47.7} & \textcolor{tabunranked}{50.6} & \textcolor{tabunranked}{55.9} & \textcolor{tabunranked}{49.5} \\
\model{} & \textbf{96.3} & \textbf{91.5} & \textbf{75.4} & \textbf{39.9} & \textbf{80.7} & \textbf{52.4} & \textbf{56.3} & \textbf{56.0} & \textbf{54.7} & \textbf{54.8} \\
\bottomrule
\end{tabular}}
  \caption{\textbf{Distance to the training data.} $d$: Chamfer distance from an item's ground truth to the nearest of the 602,431 training shapes (best of four quarter turns about the up axis; dashed: the success threshold of 0.02). \emph{Top left:} share of the items of \bench{}'s 2,000-item subset and of 3DCodeBench's 212 reference objects per bin of $d$. \emph{Top middle:} the Chamfer distance of \model{}'s predictions in \cref{tab:results} against $d$; below the diagonal, the prediction is closer to the ground truth than the nearest training shape. \emph{Top right and bottom:} success rate, and share of predictions closer than the nearest training shape (no mesh counts as farther), per bin of $d$ on the 2,000 items; points at each bin's median $d$. Retrieval outputs a training shape as is: the one whose render is most similar to the input image, or ($^\ast$) the best of the three shapes nearest to the ground truth, an oracle that needs the ground truth. $^\dagger$Reads 8 ground-truth views (gray, as in \cref{tab:results}). \model{}: as in \cref{tab:results}. Bold: best.}
  \label{fig:suppl_nearest_plot}
\end{figure*}

\begin{figure*}[tp]
  \centering
  \includegraphics[width=0.97\linewidth]{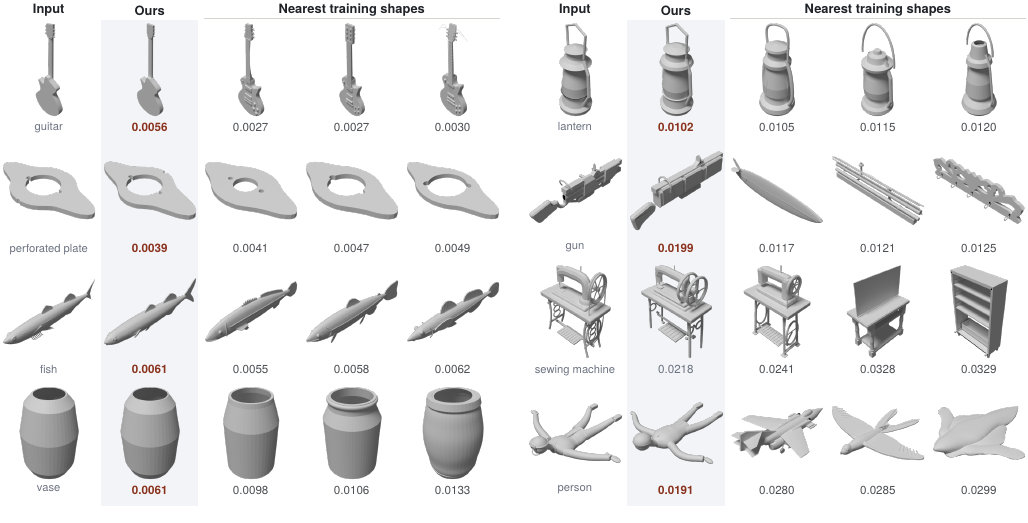}
  \caption{\textbf{Test items and their nearest training shapes.} Two items from each distance bin of \cref{fig:suppl_nearest_plot} (bottom), sorted by distance; every shape is shown in the render the model reads. Values: Chamfer distance to the item's ground truth (\model{} in bold when it succeeds; training shapes: best of four quarter turns).}
  \label{fig:suppl_nearest_gallery}
\end{figure*}

\paragraph{Reward.}
\cref{tab:suppl_reward} repeats the RL stage from the same SFT model, for the same 200 iterations, with parts of its reward.
The validity and execution tiers of \cref{eq:reward} alone help only at first: success on 600 validation objects rises from 71.8\% to about 75\% around iteration 50, but without geometric feedback falls to 70.9\% by the end.
On \bench{}, they raise the execution rate to 98.9\% but lower success by 4.0 points (95\% CI [$-5.8$, $-2.2$]): once nearly every sample runs, the samples of a group earn the same reward, so over the last ten iterations only 9.8\% of the groups have samples with different rewards, against 93.0\% with the Chamfer term.
The Chamfer term of \cref{eq:geometry} adds 9.5 points ([7.7, 11.2]), and the length penalty of \cref{eq:length} keeps this success while shortening the programs from 602 to 532 tokens on average.

\section{Transfer to Color Images}
\label{sec:suppl_color}

\model{} is trained on gray renders only (\cref{sec:suppl_data}), so color images lie outside its training distribution.
We test whether it learns to read them from a small amount of new data: color images of a tenth of the training objects, with their existing programs as targets (\cref{tab:suppl_color}).

\paragraph{Color images.}
For 60K training objects and for every item of the 2,000-item subset, the depth of the object's mesh, rendered from the viewpoint of its gray render, conditions RealVisXL V5.0, a photorealistic fine-tune of SDXL~\cite{podell2024sdxl}, through a depth ControlNet~\cite{zhang2023controlnet} (ControlNet-Union).
The prompt names the object and asks for its typical materials and colors; a mechanical part is given one of 14 materials (metals, opaque plastics or light wood) at random.
The generated image is cut out with the object's silhouette, so it shows the same shape from the same view as the gray render (\cref{fig:suppl_color}).

\paragraph{Transfer.}
Starting from \model{}, we fine-tune for one epoch on the color images of the training objects (Color SFT, learning rate $5\times10^{-6}$) and then continue RL with the reward of \cref{sec:model} for 199 iterations on batches of half color and half gray images (Hybrid RL); models are compared as in \cref{sec:suppl_scaling}.
Before this transfer, the SFT model solves 33.0\% of the color images, against 75.1\% of the gray renders, and \model{} 54.6\%, against 80.7\%.
Color SFT raises success on color images by 15.9 points, to 70.5\% (95\% CI [13.6, 18.2]), but lowers it on gray renders to 71.9\%; Hybrid RL then raises both, by 6.2 points on color images to 76.7\% ([4.3, 8.1]) and by 8.2 points on gray renders to 80.1\% ([6.4, 10.0]).
The final model raises success on color images by 22.1 points over \model{} ([20.0, 24.2]) and falls only 3.4 points short of its own success on gray renders ([1.9, 4.9]), while it stays within 0.6 points of \model{} on gray renders.
\model{} thus transfers easily to color input from a small amount of data.

\section{Generalization}
\label{sec:suppl_nearest}

\bench{} draws its test objects per source and removes only near-identical copies of them from the training data (\cref{sec:suppl_bench}), so a test object can still have close relatives among the training objects.
For each of the 2,000 items we therefore measure how close its nearest training examples are, and relate accuracy to this distance (\cref{fig:suppl_nearest_plot,fig:suppl_nearest_gallery}).

\paragraph{Nearest training examples.}
The distance $d$ of an item is the Chamfer distance of the benchmark from its ground truth to the nearest of the 602,431 training shapes, the lowest over four quarter turns about the up axis, so that a turned copy counts as seen.
A search over occupancy and distance-field descriptors of all training meshes proposes candidates for each item and turn, and $d$ is computed exactly for the best of them.
Two programs are compared by $2\,\mathrm{LCS}(a,b)/(|a|+|b|)$ over their tokens with the numbers masked, so that 1 means the same program structure as in \cref{tab:suppl_slices}, and two images by the cosine similarity of their DINOv2 features~\cite{oquab2023dinov2}.

\paragraph{How close are the test items?}
Close: a training shape lies within 0.005 of 30.6\% of the items and within the success threshold of 0.02 of 84.7\%, and the median distance is 0.008 (\cref{fig:suppl_nearest_plot}, top left).
Below about 0.005, the nearest training shape is usually a close variant of the same object; from about 0.01 on, it can be a different object of similar proportions (\cref{fig:suppl_nearest_gallery}).
3DCodeBench's reference objects lie at a similar distance (median 0.010, 81.1\% within 0.02), as most of its categories also have instances in our training data (\cref{tab:suppl_tdcb}).
Programs are less close: 27.9\% of the ground-truth programs share their structure with a training program, and the median similarity to the most similar training program is 0.91.

\paragraph{Retrieval is not enough.}
At this distance, retrieval is a strong baseline (\cref{fig:suppl_nearest_plot}, bottom).
Outputting the training shape whose render is most similar to the input image succeeds on 48.5\% of the items, as often as GPT-6 Astra (47.5\%) and TRELLIS.2 (48.6\%), and an oracle that outputs the best of the three training shapes nearest to the ground truth succeeds on 77.7\%.
\model{} succeeds on 80.7\% without such an oracle, and its prediction is closer to the ground truth than the nearest training shape on 54.8\% of the items, against 12.8\% for GPT-6 Astra and 21.7\% for TRELLIS.2 (\cref{fig:suppl_nearest_plot}, top middle).
It does not copy programs either: 68.0\% of its programs have a structure that no training program has, and of the 1,115 items with a new ground-truth structure that it solves, it solves 82.2\% with a new structure as well.

\paragraph{Accuracy and distance.}
Every method succeeds less often on items farther from our training data (\cref{fig:suppl_nearest_plot}, top right), not only \model{}, which learned from these data: GPT-6 Astra falls from 70.8\% below 0.005 to 10.5\% beyond 0.02, and TRELLIS.2 from 60.3\% to 27.1\%.
The distance $d$ is thus also a property of the item: far items are more intricate, with longer ground-truth programs (median: 345 tokens below 0.005, 749 beyond 0.02) and shapes that depart more from their convex hulls (median Chamfer distance to the hull: 0.008 below 0.005, 0.045 beyond 0.02; 0 for a convex shape).
A falling success rate alone therefore says little about generalization; what matters is how methods compare within a bin.
\model{} leads GPT-6 Astra by 25.5 to 39.7 points in every bin, and TRELLIS.2 by 33.2 to 37.3 points below 0.02 but by 12.8 beyond it.
On the 306 items (15.3\%) without a training shape within 0.02, where neither retrieval baseline succeeds on more than 1\% of the items, \model{} succeeds on 39.9\%; CADEvolve, which reads eight ground-truth views, reaches 46.1\%.
These items, together with the external benchmarks, in particular BenchCAD, whose part families do not overlap our data (\cref{sec:suppl_external}), measure how far \model{} generalizes beyond its training distribution.

\end{document}